%% file: CameraReady2027.tex
\documentclass[letterpaper]{article} % DO NOT CHANGE THIS
\usepackage{aaai2027}  % DO NOT CHANGE THIS
\usepackage[hyphens]{url}  % DO NOT CHANGE THIS
\usepackage{graphicx} % DO NOT CHANGE THIS
\usepackage{natbib}  % DO NOT CHANGE THIS AND DO NOT ADD ANY OPTIONS TO IT
\usepackage{caption} % DO NOT CHANGE THIS AND DO NOT ADD ANY OPTIONS TO IT
\usepackage{algorithm}
\usepackage{algorithmic}
\usepackage{amsmath}
\usepackage{amssymb}

\usepackage{multirow}
\usepackage{makecell}
\usepackage{newfloat}
\usepackage{listings}
\DeclareCaptionStyle{ruled}{labelfont=normalfont,labelsep=colon,strut=off} % DO NOT CHANGE THIS
\floatstyle{ruled}
\newfloat{listing}{tb}{lst}{}
\floatname{listing}{Listing}

\usepackage{booktabs}
\usepackage{todonotes}
\usepackage{array}
\usepackage{enumitem}
\usepackage[caption=false]{subfig}
\newcommand{\lwx}[1]{\textcolor{black}{#1}}
\newcommand{\crl}[1]{\textcolor{black}{#1}}
\title{RAPID: Route-Conditioned Diffusion for Controllable Motion Generation}
\author{
    Wenxing Lan\textsuperscript{\rm 1,2}, 
    Qingquan Zhang\textsuperscript{\rm 1,2}, 
    Jialin Liu\textsuperscript{\rm 2}, 
    Bo Yuan\textsuperscript{\rm 1}\corresponding, 
    Huanhuan Chen\textsuperscript{\rm 3}, 
    Xin Yao\textsuperscript{\rm 2}
}
\affiliations{
    \textsuperscript{\rm 1}Department of Computer Science and Engineering, Southern University of Science and Technology, Shenzhen, China\\
    \textsuperscript{\rm 2}School of Data Science, Lingnan University, Hong Kong SAR, China\\
    \textsuperscript{\rm 3}School of Computer Science, University of Science and Technology of China, Hefei, China\\
    \{12331255, 12431267\}@mail.sustech.edu.cn, \{jialin.liu, xinyao\}@ln.edu.hk, yuanb@sustech.edu.cn, hchen@ustc.edu.cn
}

\begin{document}

\maketitle

\begin{abstract}
	Simulation-based testing of autonomous driving systems requires realistic, topology-aware, and controllable multi-vehicle motion generation.
	However, existing diffusion-based generators typically operate in Cartesian or control spaces, leaving road topology implicit and often producing map-infeasible trajectories.
	Furthermore, existing control mechanisms either require costly inference-time optimization and carefully designed guidance objectives or are restricted to semantic behaviors predefined during training.
	We propose RAPID, a route-conditioned diffusion framework for topology-consistent multi-vehicle motion generation with flexible route-level control.
	%	\crl{RAPID represents trajectories in a compact, route-relative incremental Fren{\'e}t latent space, explicitly aligning the diffusion state space with road geometry and lane topology.
	%	Complementing this geometric alignment, a route-informed Gaussian prior constructed from lightweight motion prototypes initializes the finite-step reverse process in route- and motion-consistent regions.}
	\crl{RAPID aligns the diffusion space with road topology through a compact incremental Fren{\'e}t representation.
	A complementary route-informed Gaussian prior derived from lightweight motion prototypes initializes finite-step sampling in route- and motion-consistent regions.}
	RAPID then jointly denoises the future motions of all vehicles while conditioning on scene context, motion histories, and vehicle-specific reference routes, enabling scene-adaptive lane-sequence control without inference-time optimization or restriction to predefined semantic modes.
	%	\crl{Experiments on Argoverse~2 and WOMD demonstrate that RAPID outperforms all evaluated baselines in kinematic realism and topology compliance, reducing the off-road rate by 88\% in-domain and 94\% cross-dataset relative to the best respective baselines, while achieving over 99\% road compliance on both datasets.
	%	RAPID also achieves competitive interaction realism and ranks among the top two methods in both displacement metrics on both datasets.}
	\crl{On Argoverse~2 and WOMD, RAPID achieves the best kinematic realism and topology compliance, reducing off-road rates by 88\% and 94\%, respectively, relative to the strongest baselines, with over 99\% road compliance.
	It also achieves competitive interaction realism and top-two performance in both displacement metrics.}
	It attains a 0.998 control success rate at 1.4~s generation latency.
	Furthermore, its applications to closed-loop simulation and predictor-targeted hard-case generation highlight its potential for autonomous driving system testing.
\end{abstract}

\begin{links}
    \link{Code}{https://github.com/Joe12138/RAPID-Codebase}
    \link{Extended version}{https://aaai.org/example/extended-version}
\end{links}

\input{sections/1_introduction}
\input{sections/2_related_work}
\input{sections/3_method}

\input{sections/4_experiment}

\input{sections/5_conclusion}

\section{Supplemental Material}
In the supplementary material, we provide additional methodological and experimental details. 
\input{sections/6_appendix}

\bibliography{aaai2027}


\end{document}

%% file: sections/1_introduction.tex
\section{Introduction}

Simulation-based testing has emerged as a safe, scalable, and cost-effective approach for evaluating autonomous driving systems (ADSs)~\cite{Yan2023Learning,Lan2026AutoSceCraft}. 
A key component of simulated driving scenarios is dynamic motion generation. 
Existing motion generation methods can be broadly categorized as rule-based or learning-based, both aiming to generate realistic, diverse, and controllable traffic behaviors~\cite{Lan2026Controllable}. 
Rule-based approaches rely on handcrafted behavioral models and typically offer limited realism, whereas learning-based methods learn interactive traffic behaviors directly from driving data~\cite{Xu2023BITS}. 
Among them, diffusion models have shown particular promise for scenario generation due to their ability to synthesize diverse multi-agent motions and support flexible controllable generation~\cite{Xu2025DiffScene,Zhou2025Vehicular,Zheng2025Diffusion}.
Existing diffusion-based methods typically perform diffusion over Cartesian trajectories, or control commands~\cite{Yin2026DiffRefiner,Zhao2025DiffSCTG,Xu2026Hierarchical}. 
To control generated behaviors, many methods incorporate handcrafted objectives during inference, while recent approaches condition generation on predefined semantic modes~\cite{Huang2026Versatile,Guo2025SceneDM}.

\begin{figure}[t]
    \centering
    \includegraphics[width=0.42\textwidth]{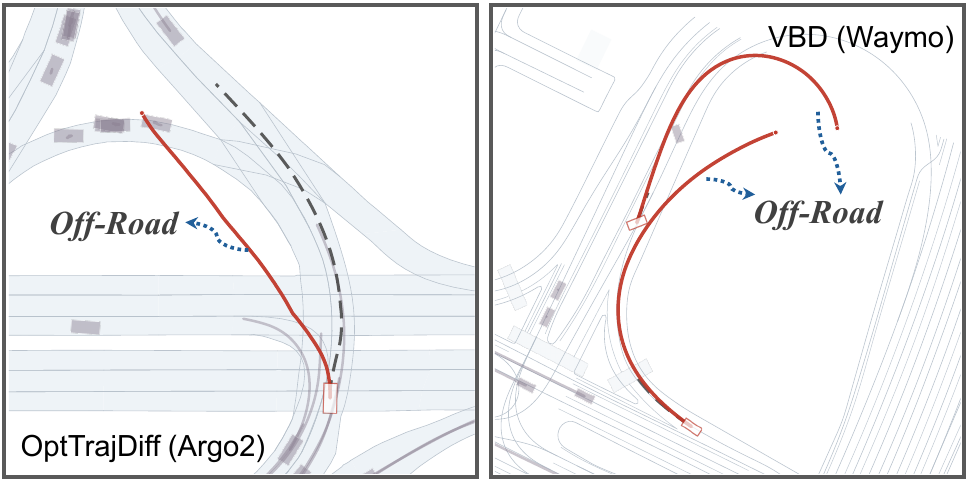}
    %\caption{Examples of off-road motion behaviors generated by diffusion-based methods. The results are produced by OptTrajDiff~\cite{Wang2024Optimizing} on Argoverse 2 and VBD~\cite{Huang2026Versatile} on WOMD, respectively.}
    %\caption{Examples of off-road trajectories generated by OptTrajDiff~\cite{Wang2024Optimizing} on Argoverse~2 and VBD~\cite{Huang2026Versatile} on WOMD.}
    \caption{Examples of off-road trajectories (red) generated by OptTrajDiff on Argoverse~2 and VBD on WOMD.}
    \label{fig:offroad_motivation}
\end{figure}

Despite recent progress, existing diffusion-based generative paradigms still face two fundamental limitations.
(i) \textit{Structural Mismatch with Road Topology:}
Representing trajectories in Cartesian coordinates or control spaces leaves their relationship with road topology implicit. Similar driving behaviors may exhibit substantially different representations across roads with varying positions, orientations, and curvatures, while constraints imposed by lane connectivity and road boundaries are not explicitly encoded. 
Thus, generated trajectories may remain dynamically plausible yet violate the underlying road structure, producing map-infeasible behaviors (cf. Figure~\ref{fig:offroad_motivation}).
% (ii) \textit{Limited and Inefficient Topology-Grounded Controllability:}
% Existing methods typically achieve controllability through inference-time guidance or predefined semantic modes. The former repeatedly evaluates handcrafted objectives and backpropagates gradients during denoising, introducing computational overhead and sensitivity to guidance hyperparameters~\cite{Wang2024Optimizing,Huang2026Versatile}. The latter relies on coarse, globally defined categories, such as turning directions or speed modes, without explicitly grounding them in scene-specific lane sequences or route geometry~\cite{Wang2025Controllable}. Consequently, existing approaches either require costly inference-time optimization or provide only coarse control that cannot reliably distinguish topologically distinct routes sharing the same semantic intent, limiting efficient and fine-grained control in complex traffic environments.
(ii) \lwx{\textit{Flexibility-Efficiency Trade-off in Controllable Generation:}
Existing methods typically rely on either inference-time guidance or predefined semantic modes for controllable generation. 
Guidance-based methods repeatedly backpropagate handcrafted objectives during denoising, increasing inference cost and making control sensitive to objective design~\cite{Wang2024Optimizing,Huang2026Versatile}. 
Mode-conditioned methods avoid this overhead but restrict control to behaviors defined during training~\cite{Wang2025Controllable}. 
Such a fixed control vocabulary lacks granularity and extensibility, failing to distinguish scene-specific lane sequences or represent behaviors beyond predefined modes.
Thus, existing methods offer flexible but costly guidance or efficient but rigid mode-based control, leaving fine-grained and scene-adaptive route specification insufficiently addressed.
}

\lwx{These limitations motivate our goal of developing a motion generator that explicitly respects road topology while supporting efficient and flexible fine-grained control.}
Thus, we propose RAPID (\underline{R}oute-Conditional \underline{A}lignment and \underline{P}rior-\underline{I}nitialized \underline{D}iffuser), a route-conditioned diffusion framework for topology-aware multi-vehicle motion generation with flexible route-level control. 
RAPID uses vehicle-specific reference routes both as geometric references for trajectory representation and as scene-specific conditions for controllable generation.
RAPID represents trajectories in a route-relative \crl{incremental} Fren{\'e}t latent space that aligns diffusion with road topology and normalizes motion patterns across diverse road geometries.
Conditioning directly on user-specified routes further enables scene-specific lane-sequence control at inference time without gradient guidance or predefined semantic modes.
For efficient finite-step sampling, RAPID constructs a route-informed Gaussian prior from lightweight route-aligned motion prototypes, initializing the reverse process in route- and motion-consistent latent regions. 
An attention-based joint denoiser then integrates scene context, motion histories, and vehicle-specific routes to capture inter-vehicle dependencies and generate coherent multi-vehicle futures.
Our core contributions are as below:
\begin{itemize}
    \item We introduce a route-conditioned \crl{incremental} Fren{\'e}t latent representation that models future motion using longitudinal increments and lateral offsets relative to vehicle-specific reference routes. By aligning the diffusion space with road geometry and lane topology, this representation normalizes motion patterns across diverse road geometries and substantially improves topology consistency.
    \item We construct a route-informed Gaussian prior from route-aligned motion prototypes. The prior approximates the route-conditioned latent distribution and initializes finite-step sampling in route- and motion-consistent regions, improving sampling quality and efficiency.
    \item We develop a route-conditioned joint generation framework that uses scene-specific reference routes as direct control inputs. Unlike guidance-based or mode-conditioned methods, RAPID enables fine-grained lane-sequence control without inference-time optimization or semantic modes predefined during training. 
    \item \lwx{Experiments on Argoverse~2 and the Waymo Open Motion Dataset (WOMD) show that RAPID consistently improves kinematic realism and topology compliance over the evaluated baselines while retaining competitive displacement accuracy. RAPID also generalizes effectively across datasets and provides accurate route-conditioned control with competitive generation latency. Its application to closed-loop simulation and predictor-targeted hard-case generation further illustrates its potential for traffic simulation and ADS testing.}
    % \item \crl{Experiments on Argoverse~2 and the Waymo Open Motion Dataset (WOMD) show that RAPID outperforms the evaluated baselines in kinematic realism and topology compliance while maintaining competitive interaction realism and displacement accuracy.
    % RAPID also generalizes effectively across datasets and achieves accurate route-conditioned control with competitive generation latency.
    % Its applications to closed-loop simulation and predictor-targeted hard-case generation highlight its potential for traffic simulation and ADS testing.}
\end{itemize}

\begin{figure*}[ht]
    \centering
    \includegraphics[width=.85\textwidth]{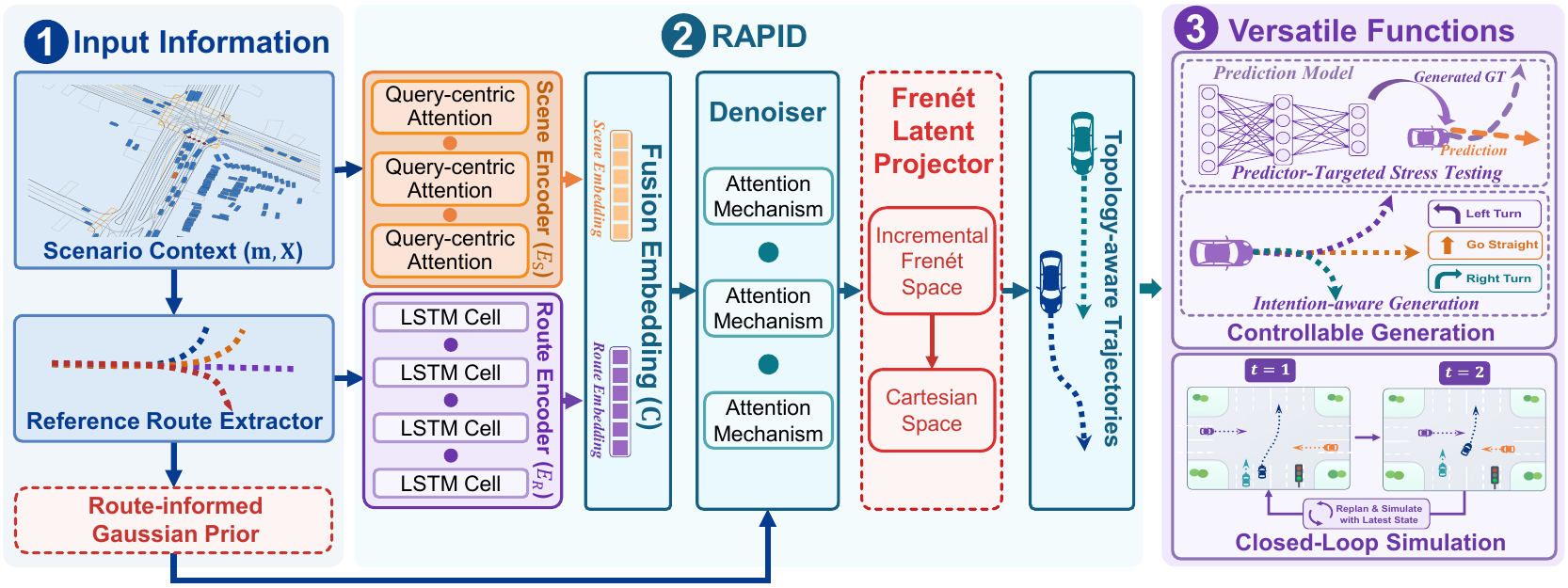}
    \caption{Overview of the proposed RAPID.}
    \label{fig:route_diff_framework}
\end{figure*}

% \begin{figure}[t]
%     \centering
%     \includegraphics[width=0.46\textwidth]{Figures/intro/motivation_column.pdf}
%     \caption{Examples of off-road motion behaviors generated by diffusion-based methods. The results are produced by OptTrajDiff on Argoverse 2 and VBD on Waymo, respectively.}
%     \label{fig:offroad_motivation}
% \end{figure}

% \begin{figure*}[!htbp]
%     \centering
%     \includegraphics[width=0.96\textwidth]{Figures/intro/motivation_row.pdf}
%     \caption{Examples of off-road motion behaviors generated by diffusion-based methods. The results are produced by OptTrajDiff~\cite{Wang2024Optimizing} on Argoverse 2 and VBD~\cite{Huang2026Versatile} on Waymo, respectively.}
%     \label{fig:offroad_motivation}
% \end{figure*}

%% file: sections/2_related_work.tex
\section{Related Work}
\paragraph{Diffusion Models for Scenario Generation.}
While early generative models (e.g., variational autoencoders~\cite{Rempe2022Generating} and generative adversarial networks~\cite{Demetriou2020Generation}) have been explored for trajectory synthesis, diffusion models~\cite{Wang2024Optimizing} have recently gained increasing prominence due to their strong capability to capture high-dimensional data distributions and support controllable generation.
Recent diffusion-based methods formulate trajectory generation with different choices of diffusion variables. 
A common line of work directly diffuses sequential Cartesian waypoints, treating future trajectories as time-indexed coordinates~\cite{Guo2025SceneDM,Jiang2024SceneDiffuser,Tan2025SceneDiffuser,Lu2024SceneControl}. 
Another line of work improves kinematic feasibility by diffusing low-level control commands, such as acceleration and heading, which are subsequently unrolled into Cartesian trajectories through vehicle dynamics models~\cite{Zhong2023Guided,Zhong2023LanguageGuided,Chang2024Safe,Huang2026Versatile,Wang2025Controllable}. 
However, both formulations still operate over temporally dense trajectory sequences, making the sampling cost grow with the prediction horizon. 
To improve sampling efficiency, recent latent diffusion approaches project trajectories into lower-dimensional representations, thereby reducing the denoising complexity while preserving generation quality~\cite{Jiang2023MotionDiffuser,Wang2024Optimizing}.

Despite these advances in state representation and inference efficiency, existing methods still suffer from a structural mismatch with road topology. 
Their generation spaces are typically defined in Cartesian coordinates, where isotropic diffusion treats all spatial directions uniformly~\cite{Song2021Score,Ho2020Denoising}. 
However, real-world driving behaviors are constrained by nonlinear lane topology and strict road boundaries, forming a structured drivable manifold. 
This mismatch makes it difficult to explicitly preserve map constraints during generation, causing trajectories that are dynamically smooth yet map-inconsistent, including off-road behaviors (cf. Figure~\ref{fig:offroad_motivation}).
\lwx{To address this issue, we reformulates trajectory generation in a route-relative incremental Fren{\'e}t latent space, explicitly aligning diffusion with lane topology and providing consistent representations of similar motion patterns across diverse road geometries.}

\paragraph{Controllable Diffusion Sampling.}
To control diffusion-based trajectory generation without exhaustive sampling, existing methods primarily rely on guided sampling or predefined semantic modes~\cite{Wang2025Controllable}. Guided sampling provides plug-and-play flexibility by injecting gradients from handcrafted objectives during denoising~\cite{Wang2024Optimizing,Huang2026Versatile,Jiang2023MotionDiffuser,Zhong2023Guided,Chang2024Safe,Lu2024SceneControl}. However, designing effective objectives for complex traffic scenarios is challenging, while repeated gradient computation introduces substantial inference overhead and may cause off-manifold drift~\cite{Wang2025Controllable}.
Predefined semantic modes avoid inference-time optimization by incorporating control signals during training~\cite{Wang2025Controllable,Jiang2024SceneDiffuser}. Nevertheless, their control space is restricted to categories defined during training, limiting fine-grained and unseen intentions at inference time. Moreover, coarse modes such as turning directions or speed levels are not explicitly grounded in scene-specific lane geometry, making precise lane-sequence control difficult.
\lwx{In contrast, RAPID conditions generation on user-specified reference routes and performs diffusion in a route-relative Fren{\'e}t space, enabling fine-grained, scene-adaptive lane-sequence control without gradient guidance or restriction to predefined semantic modes.}

% \paragraph{Controllable Scenario Generation.}
% \paragraph{Topology-Aware Trajectory Generation.}

%% file: sections/3_method.tex
%\section{Methodology}
\section{Problem Formulation}
Given a driving scenario comprising the map context $\boldsymbol{m}$ and the historical states of $N$ vehicles, denoted by $\mathbf{X}=\{\boldsymbol{x}_i\}_{i=1}^{N}$, our objective is to generate realistic and diverse future trajectories $\mathbf{Y}=\{\boldsymbol{y}_i\}_{i=1}^{N}$ that conform to the underlying road topology while supporting controllable generation.
For each vehicle $i$, a set of feasible route candidates
$\mathcal{R}_i=\{R_i^k\}_{k=1}^{K_i}$ is constructed from its
observed history and the lane graph. 
A conditioning route $R_i\in\mathcal{R}_i$ is then either
automatically selected according to its consistency with the
observed motion or explicitly specified as a route-level control
input.
Let $\mathbf{R}=\{R_i\}_{i=1}^{N}$ denote the conditioning routes of all modeled vehicles.
RAPID learns the route-conditioned joint trajectory distribution $p_{\theta} \left( \mathbf{Y} \mid \mathbf{X}, \boldsymbol{m}, \mathbf{R} \right)$, 
% \begin{equation}
% p_{\theta} \left( \hat{\mathbf{Y}} \mid \mathbf{X}, \boldsymbol{m}, \mathbf{R} \right),
% \end{equation}
where the selected routes serve as both motion conditions and geometric references for topology-compliant generation. 
Unless otherwise specified, route construction and automatic selection rely only on the observed history and map context, without accessing the logged future trajectories.

\section{RAPID}
\lwx{As illustrated in Figure~\ref{fig:route_diff_framework}, RAPID generates joint multi-vehicle futures through three tightly coupled components. First, the \emph{route-conditioned Fren{\'e}t representation} encodes each vehicle's future motion as longitudinal increments and lateral offsets relative to its reference route, which are then projected into a compact latent variable $\mathbf{Z}_{Y}$. This design aligns the diffusion space with lane topology and normalizes motion patterns across diverse road geometries. 
Second, the \emph{route-informed Gaussian prior} constructs lightweight route-aligned motion prototypes and uses their latent statistics to initialize the finite-step reverse process in route- and motion-consistent regions. 
Third, the \emph{route-conditioned joint diffusion process} denoises the future latent variables of all modeled vehicles while conditioning on their observed histories, map context, and vehicle-specific routes, thereby capturing inter-vehicle dependencies under route-level control.}

% At inference time, RAPID samples $\mathbf{Z}_{Y,T}$ from the route-informed prior, performs deterministic reverse diffusion, and decodes the resulting latent variables into incremental Fren{\'e}t trajectories before transforming them back to Cartesian coordinates. Each reference route thus serves as the coordinate basis for trajectory representation, the basis for prior construction, and the conditioning signal for joint denoising. This unified design enables topology-consistent multi-agent generation and fine-grained route-level control, while supporting closed-loop simulation and predictor-targeted hard-case generation within the same framework.

% \paragraph{Reference Route Extraction and Selection.}
% For each agent, RAPID retrieves feasible route candidates from the lane graph based on the final observed lane and its reachable successor sequences. When no route is externally specified, the candidates are ranked by their consistency with the observed history, considering the projection distances of recent positions to each route and the heading differences between the observed motion and local route directions. The highest-ranked candidate is selected as the conditioning route. Detailed route-search and ranking procedures are provided in the appendix.

\subsubsection{Route-Conditioned Fren{\'e}t Latent Representation}
To align the generative space with the underlying road topology, we transform the diffusion state space from the Cartesian coordinate system into a route-centric Fren{\'e}t frame. Given a smooth reference route $r$, a Cartesian point $p(x,y)$ within the valid projection region of the route can be represented in Fren{\'e}t coordinates as $\vec{p}(s, d) = \vec{r}(s) + d \cdot \vec{n}(s)$,
% \begin{equation} 
% \vec{p}(s, d) = \vec{r}(s) + d \cdot \vec{n}(s), 
% \end{equation}
where $s$ denotes the longitudinal position along the reference route, $d$ is the signed lateral offset from the route, and $\vec{n}(s)$ denotes the unit normal vector at $\vec{r}(s)$~\cite{Werling2010Optimal}. 
Accordingly, a Cartesian trajectory $\boldsymbol{\tau}=\{(x_t,y_t)\}_{t=1}^{T}$ can be reparameterized with respect to a reference route as $\tau_{r}=\{(s_r^t,d_r^t)\}_{t=1}^{T}$.
Rather than directly modeling the absolute longitudinal positions, we represent each future trajectory using longitudinal increments and lateral offsets: $\boldsymbol{\tau}_{F}=\{(\Delta s_r^t, d_r^t)\}_{t=1}^{T}$, 
% \begin{equation}
% \boldsymbol{\tau}_{F}=\{(\Delta s_r^t, d_r^t)\}_{t=1}^{T},
% \end{equation}
where $\Delta s_r^t=s_r^t-s^{t-1}_{r}$. 
% The longitudinal increments characterize the agent's progress along the selected route, whereas the lateral offsets describe its deviation from the route centerline. 
This incremental representation reduces sensitivity to the absolute route origin and yields a more stationary trajectory representation across different road geometries.
% Inspired by latent diffusion models that improve sampling efficiency by operating in compact representation spaces~\cite{Rombach2022High,Wang2024Optimizing,Jiang2023MotionDiffuser}, we further project the high-dimensional Fren{\'e}t trajectory into a low-dimensional latent space:
% \begin{equation}
% \boldsymbol{z}_{F}=(\tau_{r}^{\prime}-\boldsymbol{\mu}_{F})\boldsymbol{V}_{F},
% \end{equation}
% where $\boldsymbol{\mu}_{F}$ denotes the empirical mean of the Fren{\'e}t trajectories and $\boldsymbol{V}_{F}$ contains the projection bases estimated from the training set. The resulting latent representation $\boldsymbol{z}_{F}$ preserves the dominant motion patterns while reducing the dimensionality of the diffusion variables.
Inspired by latent diffusion models that improve sampling efficiency by operating in compact representation spaces~\cite{Jiang2023MotionDiffuser}, we further learn a low-dimensional linear representation of the incremental Fren{\'e}t trajectories. 
Specifically, a linear encoder projects the centered trajectory into the latent space: $\boldsymbol{z}_{F}=(\boldsymbol{\tau}_{F}-\boldsymbol{\mu}_{F})\mathbf{U}_{F}$,
% \begin{equation}
% \boldsymbol{z}_{F}=(\boldsymbol{\tau}_{F}-\boldsymbol{\mu}_{F})\mathbf{U}_{F},
% \end{equation}
where \crl{$\boldsymbol{\mu}_{F}$ denotes the empirical mean of the Fren{\'e}t trajectories, and } $\mathbf{U}_{F}$ is jointly learned with a linear decoder using reconstruction, geometry-preserving, and latent-variance objectives. 
The resulting representation retains the motion structure of route-relative trajectories while substantially reducing the dimensionality of the diffusion variables. Details are provided in the supplementary material (SM).

\subsubsection{Route-Informed Gaussian Prior}
To improve sampling efficiency, RAPID constructs a route-informed Gaussian prior in the route-conditioned Fren{\'e}t latent space, estimating an informative initialization distribution directly from route-aligned motion prototypes. Unlike optimal Gaussian diffusion~\cite{Wang2024Optimizing}, which relies on a pretrained trajectory predictor to estimate prior statistics, our prior is derived from lightweight, topology-grounded prototypes without any auxiliary network.
%To improve sampling efficiency, RAPID extends optimal gaussian diffusion~\cite{Wang2024Optimizing} in the route-conditioned Fren{\'e}t latent space by estimating an informative Gaussian distribution from route-aligned motion prototypes.
For each vehicle $i$, we construct $L$ feasible motion prototypes along its reference route $R_{i}$ based on the observed position, heading, and motion state. After transforming these prototypes into the incremental Frenét representation and projecting them into the normalized latent space, we obtain $\tilde{\mathcal{Z}}_{Y}^{R_i}=\left\{\tilde{\boldsymbol{z}}_{Y}^{R_i,l} \right\}_{l=1}^{L}$.
Their empirical mean and element-wise standard deviation are computed as
\begin{equation}
    \boldsymbol{\mu}_{Y}^{R_i}=\frac{1}{L}\sum_{l=1}^{L}\tilde{\boldsymbol{z}}_{Y}^{R_i,l}, \quad 
    \boldsymbol{\sigma}_{Y}^{R_i}=\operatorname{std}\left(\left \{\tilde{\boldsymbol{z}}_{Y}^{R_i,l} \right\}_{l=1}^{L}\right),
\end{equation}
where $\operatorname{std}(\cdot)$ is computed element-wise across the $L$ prototypes.
The resulting statistics provide an vehicle-wise Gaussian approximation to the route-conditioned clean latent distribution:
$ \tilde{p}_{0}^{R_{i}}(\boldsymbol{z}_{Y,0}^{i})=\mathcal{N}\left(\boldsymbol{\mu}_{Y}^{R_i}, \mathrm{Diag}\left((\boldsymbol{\sigma}_{Y}^{R_i})^2\right) \right)$.
% \begin{equation}
%     \tilde{p}_{0}^{R_{i}}(\boldsymbol{z}_{Y,0}^{i})=\mathcal{N}\left(\boldsymbol{\mu}_{Y}^{R_i}, \mathrm{Diag}\left((\boldsymbol{\sigma}_{Y}^{R_i})^2\right) \right)
% \end{equation}
Under an vehicle-wise marginal approximation~\cite{Wang2024Optimizing}, the joint mean and covariance are constructed as
\begin{align}
    \boldsymbol{\mu}_{Y}^{\mathbf{R}} = \left[ (\boldsymbol{\mu}_{Y}^{R_1})^{\top}, \dots, (\boldsymbol{\mu}_{Y}^{R_N})^{\top} \right]^{\top}, \quad \boldsymbol{\Sigma}_{Y}^{\mathbf{R}} = \mathbf{L}_{\mathbf{R}}\mathbf{L}_{\mathbf{R}}^{\top}, 
\end{align}
where $\mathbf{L}_{\mathbf{R}} = \mathrm{BlockDiag} \left( \mathrm{Diag}(\boldsymbol{\sigma}_{Y}^{R_1}), \dots, \mathrm{Diag}(\boldsymbol{\sigma}_{Y}^{R_N})  \right)$.
Accordingly, the route-conditioned clean joint latent distribution is approximated by $\tilde{p}_{0}^{\mathbf{R}}(\mathbf{Z}_{Y,0})=\mathcal{N}(\boldsymbol{\mu}_{Y}^{\mathbf{R}}, \boldsymbol{\Sigma}_{Y}^{\mathbf{R}})$.
% \begin{equation}
%     \tilde{p}_{0}^{\mathbf{R}}(\mathbf{Z}_{Y,0})=\mathcal{N}(\boldsymbol{\mu}_{Y}^{\mathbf{R}}, \boldsymbol{\Sigma}_{Y}^{\mathbf{R}}).
% \end{equation}
The route-scaled perturbation is sampled as $\boldsymbol{\epsilon}^{\mathbf{R}}=\mathbf{L}_{\mathbf{R}} \boldsymbol{\epsilon}$, where $\boldsymbol{\epsilon} \sim \mathcal{N}(\mathbf{0}, \mathbf{I})$.
% \begin{equation}
%     \boldsymbol{\epsilon}^{\mathbf{R}}=\mathbf{L}_{\mathbf{R}} \boldsymbol{\epsilon}, \quad \boldsymbol{\epsilon} \sim \mathcal{N}(\mathbf{0}, \mathbf{I}),
% \end{equation}
Thus, $\boldsymbol{\epsilon}^{\mathbf{R}} \sim \mathcal{N}(\mathbf{0}, \boldsymbol{\Sigma}_{Y}^{\mathbf{R}})$.
Under this construction, the route-conditioned marginal at diffusion step t satisfies $\mathbb{E}[\mathbf{Z}_{Y,t}\mid \mathbf{R}]\approx \sqrt{\bar{\alpha}_{t}}\boldsymbol{\mu}_{Y}^{\mathbf{R}}$ and $\operatorname{Cov}[\mathbf{Z}_{Y,t}\mid \mathbf{R}]\approx \boldsymbol{\Sigma}_{Y}^{\mathbf{R}}$.
% \begin{equation}
%     \mathbb{E}[\mathbf{Z}_{Y,t}\mid \mathbf{R}]\approx \sqrt{\bar{\alpha}_{t}}\boldsymbol{\mu}_{Y}^{\mathbf{R}}, \quad \operatorname{Cov}[\mathbf{Z}_{Y,t}\mid \mathbf{R}]\approx \boldsymbol{\Sigma}_{Y}^{\mathbf{R}}.
% \end{equation}
Thus, under the Gaussian approximation induced by the prototypes, $ \tilde{p}_{t}^{\mathbf{R}}(\mathbf{Z}_{Y,t})=\mathcal{N}(\sqrt{\bar{\alpha}_{t}}\boldsymbol{\mu}_{Y}^{\mathbf{R}},\boldsymbol{\Sigma}_{Y}^{\mathbf{R}})$.
% \begin{equation}
%     \tilde{p}_{t}^{\mathbf{R}}(\mathbf{Z}_{Y,t})=\mathcal{N}(\sqrt{\bar{\alpha}_{t}}\boldsymbol{\mu}_{Y}^{\mathbf{R}},\boldsymbol{\Sigma}_{Y}^{\mathbf{R}}).
% \end{equation}
The finite-step reverse process is consequently initialized as $\mathbf{Z}_{Y, T}\sim \mathcal{N}(\sqrt{\bar{\alpha}_{T}}\boldsymbol{\mu}_{Y}^{\mathbf{R}},\boldsymbol{\Sigma}_{Y}^{\mathbf{R}})$.
%Unlike OptTrajDiff, which estimates its prior statistics using a pretrained marginal trajectory predictor, RAPID derives them directly from lightweight route-aligned motion prototypes. 
% \textcolor{red}{OR REMOVE THIS SENTENCE: RAPID derives the prior statistics directly from lightweight route-aligned motion prototypes.}
The resulting prior places the initial latent variables in route- and motion-consistent regions, thereby reducing the mismatch between finite-step initialization and the route-conditioned latent distribution.

\subsubsection{Route-Conditional Joint Diffusion Process}
Given the route-conditioned Fren{\'e}t latent representations of all modeled vehicles, we denote the clean future latent variable by $\mathbf{Z}_{Y,0}=\{\boldsymbol{z}_{Y,0}^{i}\}_{i=1}^{N}$, where $\boldsymbol{z}_{Y,0}^{i}$ represents the compact Fren{\'e}t latent representation of the future trajectory of vehicle $i$. 
Rather than generating the future trajectory of each vehicle independently, RAPID performs diffusion over the joint latent variable $\mathbf{Z}_{Y,0}$. 
This joint formulation enables the model to capture inter-vehicle dependencies and promotes scene-level consistency among the generated trajectories.

The forward diffusion process progressively perturbs the clean latent variable according to
\begin{equation}
    \mathbf{Z}_{Y,t}=\sqrt{\bar{\alpha}_{t}}\mathbf{Z}_{Y,0}+\sqrt{1-\bar{\alpha}_{t}}\boldsymbol{\epsilon}^{\mathbf{R}},\quad \boldsymbol{\epsilon}^{\mathbf{R}}\sim \mathcal{N}(\mathbf{0}, \boldsymbol{\Sigma}_{Y}^{\mathbf{R}}),
\end{equation}
where $\bar{\alpha}_{t}=\prod_{k=1}^{t}\alpha_k$, $\alpha_t=1-\beta_t$, and $\{\beta_{t}\}$ is a predefined noise schedule.
To condition the denoising process on both the observed scene and the selected routes, RAPID constructs a unified scene-route condition by integrating the historical latent representations, map context, and vehicle-specific reference routes through an attention-based fusion mechanism $\mathbf{C}=\mathrm{Attention}\left(E_{S}(\boldsymbol{m, \mathbf{X}}),E_{R}(\mathbf{R}) \right)$,
% \begin{equation}
%     \mathbf{C}=\mathrm{Attention}\left(E_{S}(\boldsymbol{m, \mathbf{X}}),E_{R}(\mathbf{R}) \right),
% \end{equation}
where $E_S$, and $E_R$ denote the scene encoder, and route encoder, respectively.
The denoising network predicts the injected noise based on the noisy future latent variable, diffusion step, and scene-route condition: $\hat{\boldsymbol{\epsilon}}^{\mathbf{R}}=\boldsymbol{\epsilon}_{\theta}(\mathbf{Z}_{Y,t},t,\mathbf{C})$.
In practice, $\boldsymbol{\epsilon}_{\theta}$ is implemented as an attention-based denoiser operating jointly over all modeled vehicles. Consequently, each vehicle’s future latent representation is denoised while accounting for its interactions with other vehicles, the surrounding map context, and its corresponding reference route. Although the prior adopts an vehicle-wise block-diagonal covariance, cross-vehicle dependencies are learned by the joint denoiser rather than encoded directly in the Gaussian prior.
The model is trained using a noise-prediction objective~\cite{Ho2020Denoising}, $\mathcal{L}=\mathbb{E}_{\mathbf{Z}_{Y,0},t,\boldsymbol{\epsilon}} \left[ \left\| \boldsymbol{\epsilon}^{\mathbf{R}} - \boldsymbol{\epsilon}_{\theta}(\mathbf{Z}_{Y,t}, t, \mathbf{C}) \right\|_2^2 \right]$.
% \begin{equation}
% \mathcal{L}=\mathbb{E}_{\mathbf{Z}_{Y,0},t,\boldsymbol{\epsilon}} \left[ \left\| \boldsymbol{\epsilon} - \boldsymbol{\epsilon}_{\theta}(\mathbf{Z}_{Y,t}, t, \mathbf{C}) \right\|_2^2 \right].
% \end{equation}
At inference time, RAPID starts from the route-informed finite-step prior and applies deterministic DDIM sampling.
Given two selected diffusion levels $s<t$, the clean future latent is first estimated as $\hat{\mathbf{Z}}_{Y,0}=\frac{\mathbf{Z}_{Y,t}-\sqrt{1-\bar{\alpha}_{t}}\boldsymbol{\epsilon}_{\theta}(\mathbf{Z}_{Y,t},t,\mathbf{C})}{\sqrt{\bar{\alpha}}_{t}}$.
% \begin{equation}
%     \hat{\mathbf{Z}}_{Y,0}=\frac{\mathbf{Z}_{Y,t}-\sqrt{1-\bar{\alpha}_{t}}\mathbf{L}_{\mathbf{R}}\boldsymbol{\epsilon}_{\theta}(\mathbf{Z_{Y,t},t,\mathbf{C}})}{\sqrt{\bar{\alpha}}_{t}}.
% \end{equation}
The latent variable at the next selected level is then obtained by $\mathbf{Z}_{Y,s}=\sqrt{\bar{\alpha}_{s}}\hat{\mathbf{Z}}_{Y,0}+\sqrt{1-\bar{\alpha}_{s}}\boldsymbol{\epsilon}_{\theta}(\mathbf{Z}_{Y,t},t,\mathbf{C})$.
Because the network directly predicts the route-scaled perturbation, the route-dependent covariance need not be applied again inside each DDIM update. The route-informed mean and covariance determine the forward perturbation and finite-step initialization, while the reference-route geometry continuously influences generation through the conditional joint denoiser.

\subsubsection{Versatile Generation Functions}
Beyond one-shot generation, RAPID supports two downstream applications within a unified route-conditioned framework. 
% Reference routes provide a common control interface for targeted scenario generation, while recursive rollout enables closed-loop traffic simulation.
(1) \emph{Controllable Generation:}
RAPID enables fine-grained motion control through user-specified reference routes. 
This route-level control interface also supports predictor-targeted hard-case generation. Specifically, we identify feasible reference routes associated with large errors from a target trajectory predictor and condition RAPID on these routes. 
The resulting trajectories provide route-feasible cases that are challenging for the target predictor and can be used for model-specific stress testing. 
Whether such cases improve predictor robustness through data augmentation requires separate retraining experiments and is not evaluated in this work.
%The resulting scenarios capture underrepresented failure cases and can serve as targeted data augmentation to improve predictor generalization.
(2) \emph{Closed-Loop Simulation:}
RAPID can be recursively applied in closed-loop simulation. 
At each step, it generates multi-vehicle trajectories from the updated scene state, executes the next motion segment, and replans, enabling responsive and temporally consistent traffic rollouts.

%% file: sections/4_experiment.tex
\section{Experiments}
To evaluate RAPID, we address five research questions (RQs):
% (1) Can RAPID generate realistic and topology-consistent multi-vehicle motion behaviors?
% (2) How well does RAPID generalize across different datasets?
% (3) Can RAPID achieve accurate route-conditioned control while maintaining generation quality with lower inference latency?
% (4) How do the trajectory representation and initialization prior contribute to RAPID's performance?
% (5) Can RAPID support downstream applications, including closed-loop simulation and predictor-targeted hard-case generation for stress testing?
(1) How realistic and topology-consistent are the multi-vehicle behaviors RAPID generates?
(2) How well does RAPID generalize across datasets and traffic environments?
(3) How accurately does RAPID follow route-level control, and at what cost in generation quality and inference latency?
(4) How do the route-conditioned trajectory representation and the route-informed prior each contribute to RAPID's performance?
(5) How effectively does RAPID support downstream applications such as closed-loop simulation and predictor-targeted hard-case generation?
% Supplementary materials detail the experiments, including the design, evaluation metrics, implementation details, additional experimental results, etc.
SM detail the experiments, including the design, evaluation metrics, implementation details, additional experimental results, etc.
% component-wise results 

\begin{figure}[t]
    \centering
    \includegraphics[width=0.4\textwidth]{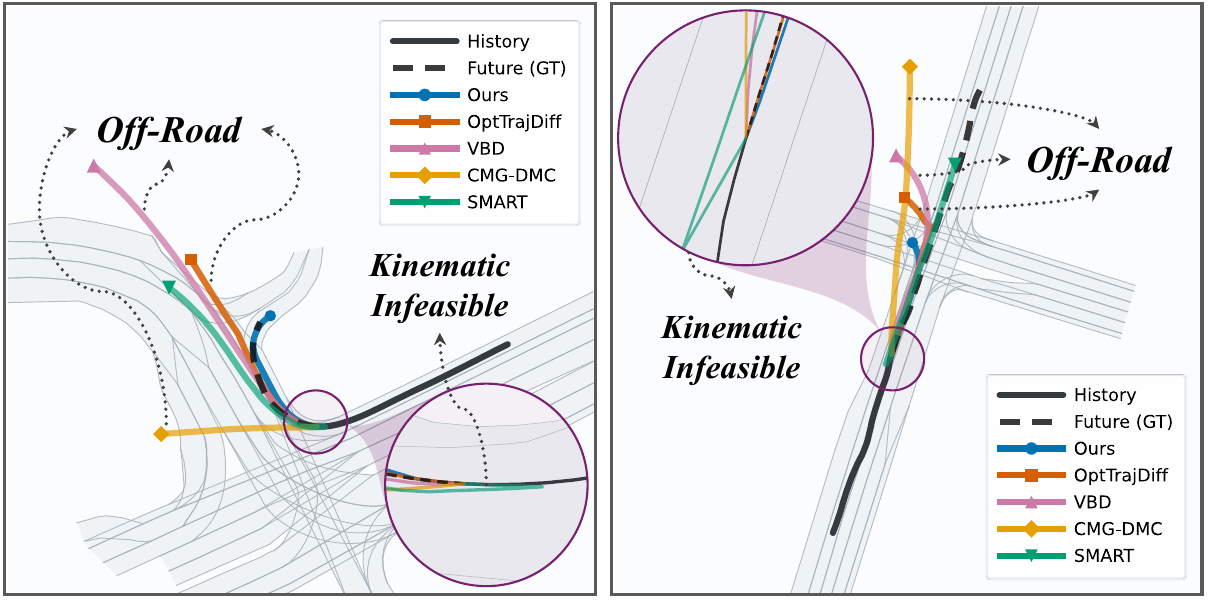}
    % \caption{Qualitative comparison of generated trajectories across different methods. For clarity, only one vehicle is visualized in each scenario. }
    \caption{Qualitative comparison of generated trajectories across methods. One vehicle is shown per scenario for clarity.}
    \label{fig:open_loop_qualitative_res}
\end{figure}
\subsection{Experiment Setup}
\subsubsection{Real-world Datasets}
We evaluate RAPID on two large-scale real-world motion datasets: Argoverse 2~\cite{Wilson2021Argoverse} and WOMD~\cite{Ettinger2021Large} datasets. 
Both datasets provide annotated vehicle trajectories and HD maps across diverse and highly interactive driving scenarios.

\subsubsection{Compared SOTAs}
%We benchmark RAPID against three recent controllable diffusion-based generators, OptTrajDiff~\cite{Wang2024Optimizing}, VBD~\cite{Huang2026Versatile}, and CMG-DMC~\cite{Wang2025Controllable}, as well as SMART~\cite{Wu2024SMART}, a decoder-only Transformer-based generator with strong generalization ability.
We benchmark RAPID against three recent controllable diffusion-based generators, OptTrajDiff~\cite{Wang2024Optimizing}, VBD~\cite{Huang2026Versatile}, and CMG-DMC~\cite{Wang2025Controllable}, as well as SMART~\cite{Wu2024SMART}, a decoder-only Transformer-based generator with strong generalization ability.

% \subsubsection{Implementation Details}
\subsubsection{Evaluation Metrics}
% We evaluate scenario generation using ten metrics across three dimensions: 
% (1) \textbf{Realism:}
% Following the Waymo Open Sim Agents Challenge (WOSAC), we evaluate the distributional realism of generated trajectories using four kinematic metrics: linear speed, linear acceleration, angular velocity, and angular acceleration. We also report minimum Average Displacement Error (minADE) and minimum Final Displacement Error (minFDE) for reference. Since scenario generation aims to produce diverse and plausible futures rather than replicate the ground-truth trajectory, these displacement errors are treated as secondary metrics.
% (2) \textbf{Road Compliance:}
% We use the Off-Road Rate (ORR) and Road Compliance Rate (RCR) to evaluate spatial validity. ORR measures the proportion of generated trajectories that leave the drivable area, while RCR measures the proportion that remain on valid road regions consistent with lane directions and traffic rules.
% (3) \textbf{Controllability:}
% We report the Control Success Rate (CSR), which measures the proportion of generated samples that satisfy the specified control condition. Generation latency is measured as the average wall-clock time required to generate one scenario.
% We evaluate scenario generation using 7 metrics across three dimensions:
\crl{We evaluate scenario generation across three dimensions:}
(i) \emph{Realism:}
%Following the Waymo Open Sim Agents Challenge (WOSAC), we assess kinematic realism using distributional metrics for \emph{linear speed}, \emph{linear acceleration}, \emph{angular velocity}, and \emph{angular acceleration}. We also report \emph{minimum Average Displacement Error (minADE)} and \emph{minimum Final Displacement Error (minFDE)} as secondary reference metrics.
% Following the Waymo Open Sim Agents Challenge (WOSAC)~\cite{Montali2023The}, we assess kinematic realism using distributional metrics for linear speed, linear acceleration, angular velocity, and angular acceleration. We also report minimum Average/Final Displacement Error (minA/FDE)~\cite{Lan2024Implicit}.
Following the Waymo Open Sim Agents Challenge (WOSAC)~\cite{Montali2023The}, we assess \crl{kinematic, interaction, and map realism using distributional metrics}.
We also report minimum Average/Final Displacement Error (minA/FDE)~\cite{Lan2024Implicit} \crl{as supplementary measures of agreement with the logged trajectories}.
\crl{Additional evaluations of motion diversity and kinematic feasibility are provided in SM.}
% \crl{We additionally report WOSAC-based interactive and map metrics, including the collision score, for open-loop generation in the supplementary material.}
% \crl{Displacement metrics are computed using six trajectory samples per agent, whereas WOSAC-based metrics are evaluated over 32 stochastic scene rollouts, as detailed in the supplementary material.}
(ii) \emph{Topology Compliance:}
We report the Off-Road Rate (ORR) and Road Compliance Rate (RCR)~\cite{Suo2021TrafficSim}. ORR measures the proportion of trajectories leaving the drivable area, whereas RCR measures the proportion that remain on lane sequences topologically reachable from the vehicle's final observed lane according to the lane-connectivity graph.
\crl{Both metrics are independent of the conditioning route and assess compliance with the underlying road geometry and lane topology.}
(iii) \emph{Controllability and Efficiency:}
% \crl{In contrast to ORR and RCR, the Control Success Rate (CSR) measures adherence to the specified control condition, while Generation Latency (GL) denotes the average wall-clock time required to generate one desired scenario~\cite{Lan2026Controllable}.}
Control Success Rate (CSR) measures the proportion of samples satisfying the specified control condition, while Generation Latency (GL) denotes the average wall-clock time required to generate one desired scenario~\cite{Lan2026Controllable}.
More details are provided in SM.

\subsection{RQ1: Realistic and Topology-Aware Generation}
%\subsubsection{Quantitative Results}
%Table~\ref{tab:open_loop_eva} compares RAPID with the baselines in terms of kinematic realism, road compliance, and displacement accuracy. On the Argoverse~2 validation set, RAPID achieves the best results across all four kinematic metrics, outperforming the strongest baseline by 30.9\%, 17.0\%, 7.2\%, and 2.5\%, respectively. These improvements indicate that RAPID more faithfully reproduces the translational and rotational dynamics of logged trajectories.
%RAPID also exhibits strong road compliance, achieving an ORR of 0.169\% and an RCR of 99.775\%. Relative to the strongest baselines, it reduces ORR by 88.2\% and improves RCR by 2.206\%. In contrast, VBD and CMG-DMC generate substantially more off-road and topologically non-compliant trajectories. These results demonstrate that RAPID more reliably preserves drivable-area constraints and lane connectivity.
%RAPID further achieves competitive displacement accuracy, ranking second with a minADE of 2.492 and a minFDE of 6.452, both close to those of OptTrajDiff. This minor gap is accompanied by substantial gains in kinematic realism and road compliance. Since minADE and minFDE measure similarity to a single recorded future rather than the plausibility of diverse outcomes, we treat them as secondary metrics for scenario generation.

\begin{table}[t]
	\small
	\centering
	\setlength{\tabcolsep}{0.5pt}
    \resizebox{\linewidth}{!}{
	\begin{tabular}{cccc>{\centering\arraybackslash}p{1.8cm}
			>{\centering\arraybackslash}p{1.1cm}}
		\toprule
		\multirow{3}{*}{Method} & \multicolumn{3}{c}{Realism} & \multicolumn{2}{c}{Topology Compliance}\\
		\cmidrule(lr){2-4} \cmidrule(lr){5-6}
		& Kinematic & minADE & minFDE & ORR  & RCR \\
		& Metric ($\uparrow$) & ($\downarrow$) & ($\downarrow$) & ($\downarrow$) & ($\uparrow$)  \\
		\midrule
		\multicolumn{6}{c}{\textit{Testing Performance on Argoverse 2 Validation Set}}\\
		\midrule
		SMART & 0.408 & 4.224 & 7.229 & \underline{1.434} & \underline{97.569} \\
		\midrule
		OptTrajDiff & \underline{0.442} & \textbf{2.283} & \textbf{5.907} & 1.507 & 97.533 \\
		\midrule
		VBD & 0.404 & 3.720 & 8.903 & 5.230 & 94.014 \\
		\midrule
		CMG-DMC & 0.367 & 5.269 & 14.486 & 17.856 & 80.345 \\
		\midrule
		Ours & \textbf{0.507} & \underline{2.492} & \underline{6.452} & \textbf{0.169} & \textbf{99.775} \\
		\midrule
		\multicolumn{6}{c}{\textit{Cross-dataset Generalization Performance on WOMD Validation Set}} \\
		\midrule
		SMART & 0.428 & 6.629 & 8.278 & 14.948 & 83.491 \\
		\midrule
		OptTrajDiff & \underline{0.468} & \textbf{1.378} & \underline{3.577} & \underline{13.377} & \underline{85.738} \\
		\midrule
		VBD & 0.326  & 8.351  & 18.158  & 32.988  & 61.423 \\
		\midrule
		CMG-DMC & 0.376 & 2.895 & 7.996 & 35.776 & 53.015\\
		\midrule
		Ours & \textbf{0.477} & \underline{1.714}  & \textbf{3.362} & \textbf{0.815} & \textbf{99.144} \\
		\bottomrule
	\end{tabular}
    }
	\caption{Quantitative comparison of RAPID with baselines on Argoverse 2 and WOMD. \textbf{Bold} and \underline{underline} indicate the best and second-best performance, respectively. Supplementary materials provide detailed component-wise results.}
	\label{tab:open_loop_eva_overview}
\end{table}

\subsubsection{Quantitative Results: Improved Realism and Topology Compliance}
Table~\ref{tab:open_loop_eva_overview} compares RAPID with the baselines in terms of kinematic realism, topology compliance, and displacement accuracy.
The reported kinematic metric averages four WOSAC scores: linear speed, linear acceleration, angular velocity, and angular acceleration.
On the Argoverse~2 validation set, RAPID achieves the highest kinematic score of 0.507, outperforming the strongest baseline by 14.7\%.
This improvement indicates a closer match to the translational and rotational motion distributions of logged trajectories.
RAPID also demonstrates strong topology compliance, achieving an ORR of 0.169\% and an RCR of 99.775\%.
Compared with the strongest baselines, it reduces ORR by 88.2\% and improves RCR by 2.206 percentage points.
RAPID further achieves competitive displacement accuracy, ranking second with a minADE of 2.492 and a minFDE of 6.452.
%\crl{Further analysis in SM (SRQ2) reveals that reference-route mismatches contribute substantially to the displacement gap relative to OptTrajDiff.}
%\crl{RAPID also achieves competitive interaction realism and the highest map realism.
%Additional evaluations in SM reveal higher motion diversity than OptTrajDiff and improved kinematic feasibility over the compared baselines.
%SM further examines the impact of reference-route selection on displacement accuracy (SRQ2) and the stability of performance improvements across random seeds (SRQ4).}
\crl{Additional results in SM show competitive interaction realism, superior aggregate map realism, higher diversity than OptTrajDiff, and improved kinematic feasibility over the compared baselines.
SRQ2 and SRQ4 further analyze the displacement gap and performance stability across seeds, respectively.}

\subsubsection{Qualitative Results}
We qualitatively compare RAPID with baseline methods in Figure~\ref{fig:open_loop_qualitative_res}. 
%For clarity, only one vehicle is visualized in each scenario. 
\emph{RAPID generates smooth trajectories that closely follow the ground truth and remain consistent with road geometry}, whereas several baselines exhibit off-road deviations or kinematically infeasible motion.

\subsection{RQ2: Effective Cross-Dataset Generalization}
To evaluate cross-dataset generalization, we test models trained on Argoverse~2 using the WOMD validation set without further fine-tuning.
As shown in Table~\ref{tab:open_loop_eva_overview}, RAPID achieves the highest aggregate kinematic score of 0.477, outperforming the strongest baseline by 1.9\%.
This improvement indicates that RAPID preserves realistic motion distributions under substantial dataset and traffic-environment shifts.
RAPID also demonstrates strong topology compliance, achieving an ORR of 0.815\% and an RCR of 99.144\%.
Compared with the strongest baselines, it reduces ORR by 93.9\% and improves RCR by 13.406 percentage points.
RAPID further achieves the best minFDE of 3.362 and the second-best minADE of 1.714.
%\crl{RAPID also achieves the second-highest interaction and collision scores of 0.782 and 0.842, respectively, while attaining the highest aggregate map score of 0.767.
%Additional results in SM reveal higher motion diversity than OptTrajDiff, even when RAPID's diversity is measured within individual reference routes.
%Multi-seed evaluations in SM (SRQ4) further support the stability of RAPID's advantages over OptTrajDiff in kinematic realism and topology compliance.}
\crl{Additional results in SM show competitive interaction realism, superior map realism, higher diversity than OptTrajDiff, and stable kinematic and topology gains across seeds (SRQ4).}
Thus, these results show that \emph{RAPID generalizes effectively across datasets while maintaining realistic, diverse, and topology-consistent generation.}

\begin{table}[t]
	\centering
	\small
	\begin{tabular}{ccccc}
		\toprule
		Method & Guide & CSR ($\uparrow$) & ORR ($\% \downarrow$)  & GL (s $\downarrow$) \\
		\midrule
		\multirow{2}{*}{OptTrajDiff} & Goal & \underline{0.895} & \underline{1.681} & 1.833 \\
		\cmidrule{2-5}
		& Route & 0.868 & 4.995 & 2.582 \\
		\midrule
		\multirow{2}{*}{VBD} & Goal & 0.869 & 2.381  & 31.966\\
		\cmidrule{2-5}
		& Route & 0.891 & 6.641  & 32.007\\ 
		\midrule
		CMG-DMC & Semantic & 0.812 & 8.594  & \textbf{0.439}\\
		\midrule
		Ours & Route & \textbf{0.998} & \textbf{0.523} &  \underline{1.407}\\
		\bottomrule
	\end{tabular}
	\caption{Quantitative comparison of RAPID with baselines for controllable generation on the Argoverse 2 val dataset. %\textbf{Bold} and \underline{underlined} values indicate the best and second-best performance, respectively.
	}
	\label{tab:controllable_gen}
\end{table}

\subsection{RQ3: Balanced Route-Conditioned Control}
\subsubsection{Quantitative Results}
Table~\ref{tab:controllable_gen} shows that RAPID achieves the highest controllability, with a CSR of 0.998, surpassing the strongest baseline by 11.5\%. It also records the lowest ORR of 0.523\%, corresponding to a 68.9\% relative reduction over the best baseline. 
These results demonstrate that RAPID accurately follows specified reference routes while preserving map feasibility.
RAPID further achieves a generation latency of 1.407, ranking second overall and reducing latency by 23.2\% and 45.5\% relative to the goal- and route-guided variants of OptTrajDiff, respectively. Although CMG-DMC is faster, its markedly lower CSR and higher ORR reveal a clear trade-off in controllability and road compliance. 
Thus, \emph{RAPID provides the best balance among route-level control, topology consistency, and inference efficiency.}

\subsubsection{Qualitative Results}
\begin{figure}[t]
    \centering
    \includegraphics[width=0.85\linewidth]{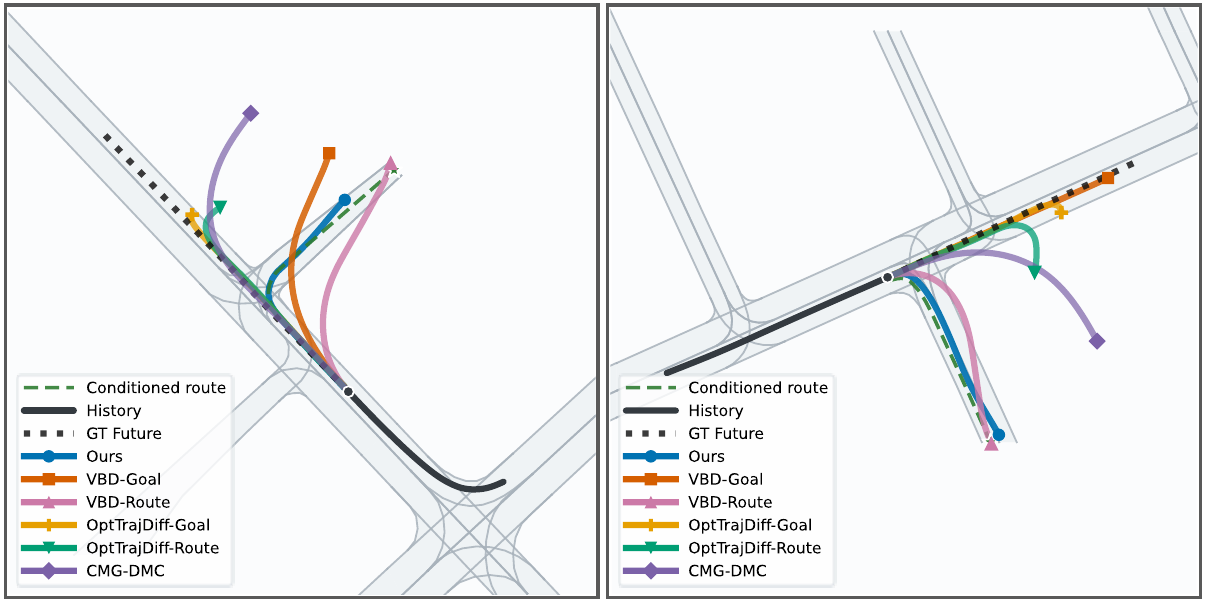}
    \caption{Qualitative comparison of trajectories generated by different methods for controllable scenario generation.}
    \label{fig:qualitative_controllable_gen}
\end{figure}

Figure~\ref{fig:qualitative_controllable_gen} compares the trajectories generated under the same route-level control signals. 
RAPID consistently generates smooth trajectories that closely follow the specified reference route while remaining continuous with the observed history.
In contrast, goal-guided baselines may approach the desired endpoint but follow a topologically different lane sequence, whereas existing route-guided methods exhibit larger deviations from the conditioned route, particularly around intersections and turning regions. 
These results show that \emph{RAPID translates route-level conditions into accurate and topology-consistent motion generation.}

\begin{table}[t]
	\small
	\centering
	\setlength{\tabcolsep}{3pt}
	\begin{tabular}{ccccccc}
		\toprule
		Repres- & \multirow{2}{*}{Prior}  & Kinematic & minADE& minFDE & ORR & RCR \\
		entation & &  Metric ($\uparrow$)  &  ($\downarrow$)  & ($\downarrow$)  &  (\% $\downarrow$)  & (\% $\uparrow$) \\
		\midrule
		\crl{AC} & \crl{SG} & \crl{0.423} & \crl{1.358} & \crl{3.496} & \crl{16.684} & \crl{81.185}\\
		\midrule
		\makecell[c]{AC} & RI & 0.407 & 2.086 & 5.360 & 23.629 & 74.280 \\
		\midrule
		\makecell[c]{AF}  & RI & 0.417 & 2.194 & 5.428 & 0.764 & 99.083 \\
		\midrule
		IF & SG & 0.427 & \textbf{1.357} & \textbf{3.411} & 14.565 & 83.682 \\
		\midrule
		IF & PI  & 0.426 & 1.469 & 3.641 & 14.191 & 83.887\\
		\midrule
		\makecell[c]{IF} & RI  & \textbf{0.507} & 2.492 & 6.452 & \textbf{0.169} & \textbf{99.775}\\
		\bottomrule
	\end{tabular}
	\caption{Effects of trajectory representation and initialization prior under 10-step sampling. AC: absolute Cartesian; AF: absolute Fren{\'e}t; IF: incremental Fren{\'e}t; RI: route-informed; SG: standard Gaussian; PI: predictor-informed.}
	\label{tab:representation_ablation}
\end{table}

\begin{figure*}[ht]
	\centering
	\includegraphics[width=0.84\linewidth]{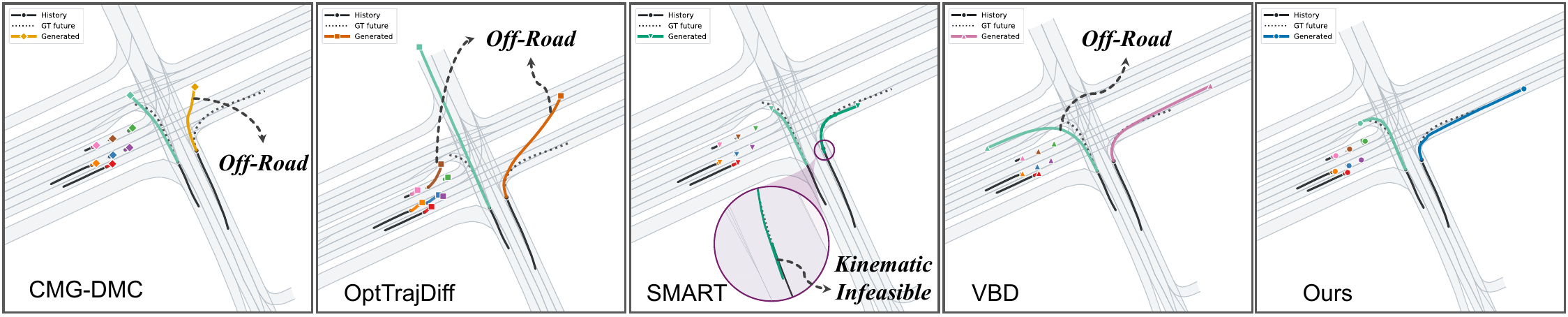}
	\caption{Qualitative comparison of RAPID with baseline methods in closed-loop simulation on the Argoverse 2 dataset.}
	\label{fig:qualitative_closed_loop}
\end{figure*}
\subsection{RQ4: Ablation Study}
Table~\ref{tab:representation_ablation} evaluates trajectory representation and initialization prior under 10-step sampling.
\crl{With the RI prior construction strategy fixed, replacing AC with AF reduces ORR from 23.629\% to 0.764\% and increases RCR from 74.280\% to 99.083\%.
IF further achieves the best kinematic score (0.507), ORR (0.169\%), and RCR (99.775\%), highlighting the benefits of modeling longitudinal increments.}

\crl{Replacing SG with RI increases ORR from 16.684\% to 23.629\% under AC but reduces it from 14.565\% to 0.169\% under IF.
These contrasting effects reveal the synergy between Frenét-based geometric alignment and route-informed initialization.
Under IF, RI outperforms SG and PI in kinematic realism and topology compliance but yields higher displacement errors, potentially due to limited coverage of the logged future.
Oracle-route analysis in SM (SRQ2) shows that reference-route mismatches partly explain this gap.
However, RAPID ranks among the top two methods in both displacement metrics on both datasets (Table~\ref{tab:open_loop_eva_overview}).
Further analyses in SM examine learned diffusion-based refinement, route conditioning, joint denoising, and prior variance sensitivity.}

% \begin{table*}[t]
%     \small
%     \centering
%     \setlength{\tabcolsep}{3pt}
%     \begin{tabular}{cccccccc}
%         \toprule
%          Representation & Prior  & Kinematic Metric ($\uparrow$) & minADE ($\downarrow$) & minFDE ($\downarrow$) & ORR (\% $\downarrow$)  & RCR (\% $\uparrow$)\\
%          % &  &  & &  &  \\
%          \midrule
%          \makecell[c]{Absolute Cartesian} & Route-Informed & 0.407 & 2.086 & 5.360 & 23.629 & 74.28 \\
%          \midrule
%          \makecell[c]{Absolute Fren{\'e}t}  & Route-Informed & 0.417 & 2.194 & 5.428 & 0.764 & 99.083 \\
%          \midrule
%          Incremental Fren{\'e}t & Standard Gaussian & 0.427 & \textbf{1.357} & \textbf{3.411} & 14.565 & 83.682 \\
%          \midrule
%          Incremental Fren{\'e}t & Predictor  & 0.426 & 1.469 & 3.641 & 14.191 & 83.887\\
%          \midrule
%          \makecell[c]{Incremental Fren{\'e}t} & Route-Informed  & \textbf{0.507} & 2.492 & 6.452 & \textbf{0.169} & \textbf{99.775}\\
%          \bottomrule
%     \end{tabular}
%     \caption{Effects of trajectory representation and initialization prior under 10-step sampling.}
%     \label{tab:representation_ablation}
% \end{table*}

\begin{figure}[t]
	\centering
	\includegraphics[width=0.64\linewidth]{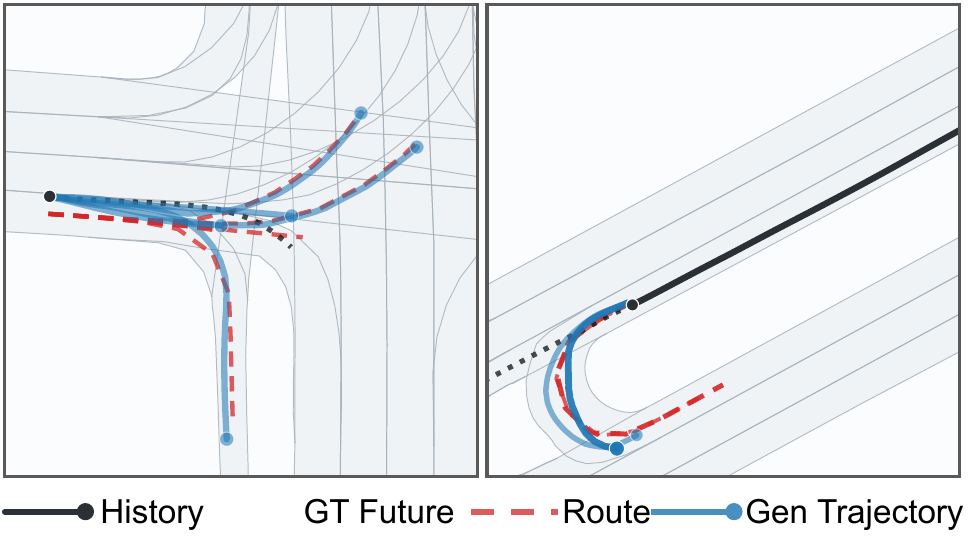}
	%\caption{Qualitative examples of intention-aware controllable scenario generation.}
	\caption{Examples of intention-aware scenario generation.}
	\label{fig:intention_aware_gen}
\end{figure}

\begin{figure}[t]
	\centering
	\includegraphics[width=0.9\linewidth]{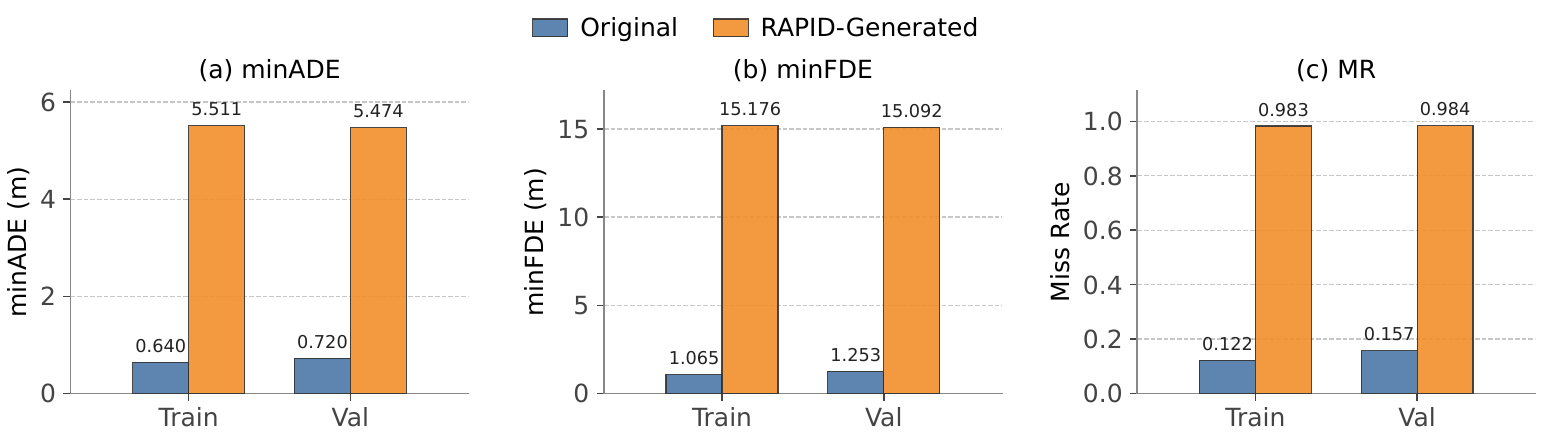}
	\caption{QCNet prediction performance on original and RAPID-generated scenarios from the Argoverse~2.}
	\label{fig:safety_critical_compare}
\end{figure}

\subsection{RQ5: Representative Downstream Applications}
%\subsubsection{Closed-Loop Simulation}
%As shown in Table~\ref{tab:closed-loop-eva-overview}, RAPID achieves the highest overall realism score of 0.673, outperforming the strongest baseline, OptTrajDiff, by 4.0\%, and ranks first on nine of the ten individual metrics. 
%It obtains the best scores for linear speed, linear acceleration, and angular velocity, while ranking second for angular acceleration. 
%RAPID also consistently outperforms all baselines on the interaction metrics, including distance to objects, collision, and time to collision, indicating more realistic and stable multi-agent interactions. 
%Moreover, its leading distance-to-road-edge and off-road scores demonstrate that the route-conditioned Fren{\'e}t representation effectively preserves road compliance throughout recursive rollouts. 
%Furthermore, as illustrated in Figure~\ref{fig:qualitative_closed_loop}, RAPID generates multi-agent trajectories that remain consistent with road geometry, whereas several baselines exhibit off-road deviations or kinematically infeasible motions.
%Overall, these results confirm that RouteDiff sustains realistic, stable, and topology-consistent behavior in closed-loop simulation.

\subsubsection{Closed-Loop Simulation}
As shown in Table~\ref{tab:closed-loop-eva-overview}, RAPID achieves the highest overall realism score of 0.673, outperforming the strongest baseline, OptTrajDiff, by 4.0\%. It also obtains the best aggregate kinematic, interaction, and map scores of 0.449, 0.766, and 0.874, improving upon the strongest baseline in each category by 5.4\%, 2.5\%, and 1.2\%, respectively. 
Detailed component-wise results are provided in the supplementary material. 
These gains indicate that RAPID better preserves realistic motion dynamics, multi-vehicle interactions, and road compliance throughout recursive rollouts.
%\crl{Detailed component-wise closed-loop results are provided in SM.}
%\crl{SM also further evaluates closed-loop kinematic feasibility under explicit acceleration and steering curvature constraints, showing that RAPID achieves competitive feasibility during recursive rollouts.}
\crl{SM provides detailed component-wise results and further demonstrates RAPID's competitive kinematic feasibility in closed-loop simulation.}
As illustrated in Figure~\ref{fig:qualitative_closed_loop}, RAPID generates multi-vehicle trajectories consistent with road geometry, whereas several baselines exhibit off-road deviations or kinematically infeasible motions. 
Both quantitative and qualitative results demonstrate that \emph{RAPID maintains realistic and topology-consistent behavior in closed-loop simulation.}

\begin{table}[t]
    \small
    \centering
    \setlength{\tabcolsep}{4pt}
    \begin{tabular}{ccccc}
        \toprule
         Method & \makecell[c]{Meta\\Realism ($\uparrow$)} & \makecell[c]{Kinematic\\Metric ($\uparrow$)} & \makecell[c]{Interactive\\Metric ($\uparrow$)} & \makecell[c]{Map\\Metric ($\uparrow$)} \\
         \midrule
         SMART & 0.626 & 0.382 & 0.709 & \underline{0.864} \\
         \midrule
         OptTrajDiff & \underline{0.647} & \underline{0.426} & 0.726 & 0.859\\
         \midrule
         VBD & 0.634 & 0.369 & \underline{0.747} & 0.860\\
         \midrule
         CMG-DMC & 0.601 & 0.382 & 0.690 & 0.796\\
         \midrule
         Ours & \textbf{0.673} & \textbf{0.449} & \textbf{0.766} & \textbf{0.874}\\
         \bottomrule
    \end{tabular}
    \caption{Quantitative comparison of RAPID with baselines in closed-loop simulation on the Argoverse 2 validation dataset. 
    %\textbf{Bold} and \underline{underlined} values indicate the best and second-best performance, respectively.
    }
    \label{tab:closed-loop-eva-overview}
\end{table}

\subsubsection{Controllable Generation}
We evaluate RAPID's controllability through two downstream applications: 
(1) \textit{Intention-Aware Scenario Generation:}
As shown in Table~\ref{tab:controllable_gen} and Figure~\ref{fig:intention_aware_gen}, RAPID generates realistic and road-aware trajectories that accurately follow user-specified route intentions. The qualitative examples further show that RAPID can produce flexible route-aware futures given the same motion history. This route-level controllability enables targeted scenario generation for evaluating ADS components, including prediction, planning, and control.
(2) \textit{Predictor-Targeted Hard-Case Generation:}
% We evaluate whether RAPID can generate route-feasible cases that are challenging for a target trajectory predictor. Specifically, we identify reference routes associated with large QCNet prediction errors and use these routes to condition scenario generation. As shown in Figure 7, QCNet performs substantially worse on the generated cases than on the corresponding original data. On the training split, minADE and minFDE increase from 0.640 and 1.065 to 5.511 and 15.176, respectively, while the miss rate increases from 0.122 to 0.983. Similar degradation is observed on the validation split.
% These results show that, under the evaluated route-selection protocol, RAPID can generate route-feasible cases that are challenging for QCNet. They do not by themselves establish that the generated cases are safety-critical, that the difficulty transfers to other predictors, or that using these cases for training improves predictor robustness. Cross-model evaluation and retraining-based validation are left for future work.
We evaluate whether RAPID can generate route-feasible scenarios that challenge QCNet. As shown in Figure~\ref{fig:safety_critical_compare}, QCNet performs substantially worse on RAPID-generated scenarios than on the corresponding original data. These results demonstrate RAPID's ability to expose predictor-specific failure cases, while broader safety and robustness claims require further evaluation.

%% file: sections/5_conclusion.tex
\section{Conclusion}
We presented RAPID, a route-conditioned diffusion framework for topology-aware multi-vehicle motion generation with flexible route-level control.
\crl{RAPID combines an incremental Frenét latent representation with a route-informed Gaussian prior to achieve geometric alignment and route-aware finite-step initialization, while a joint denoiser models inter-vehicle dependencies under explicit route conditioning.}
Vehicle-specific reference routes enable fine-grained lane-sequence control without inference-time optimization or predefined semantic modes.
%\crl{Experiments on Argoverse~2 and WOMD demonstrate superior kinematic realism and topology compliance, competitive interaction realism and displacement accuracy, and effective cross-dataset generalization.
%Additional analyses reveal the complementary contributions of RAPID's components, its ability to generate diverse motions within individual reference routes, and the stability of its performance advantages over OptTrajDiff across random seeds.}
\crl{Experiments on Argoverse~2 and WOMD demonstrate superior kinematic realism and topology compliance, competitive interaction realism and displacement accuracy, and strong cross-dataset generalization.
Additional analyses highlight component complementarity, within-route motion diversity, and stable kinematic and topology gains over OptTrajDiff across random seeds.}
RAPID achieves accurate route-conditioned control with competitive generation latency.
Its applications to closed-loop simulation and predictor-targeted hard-case generation show its potential for traffic simulation and ADS testing.

%% file: sections/6_appendix.tex
\section{Methodology}
In this section, we describe more technique details for the proposed RAPID.

\subsection{Compact Fren{\'e}t Latent Representation}
Compact and expressive latent representations enable diffusion models to generate high-quality trajectories efficiently~\cite{Jiang2023MotionDiffuser,Wang2024Optimizing}. 
Motivated by~\cite{Wang2024Optimizing}, we employ a linear mapping (LM) to project route-relative incremental Fren{\'e}t trajectories into a compact latent space.

Let $\boldsymbol{\tau}_{F}^{\prime} \in \mathbb{R}^{2H}$ denote a flattened incremental Fren{\'e}t trajectory over $H$ future steps, and let $\boldsymbol{\mu}_{F}\in \mathbb{R}^{2H}$ be its empirical mean estimated from the training set.
We first center the trajectory as $\boldsymbol{\varkappa}_{F}=\boldsymbol{\tau}_{F}^{\prime}-\boldsymbol{\mu}_{F}$.
We then introduce a linear encoder $\mathcal{G}_{F}: \mathbb{R}^{2H} \rightarrow \mathbb{R}^{d_{z}}$ and a linear decoder $\mathcal{F}_{F}: \mathbb{R}^{d_{z}} \rightarrow \mathbb{R}^{2H}$, parameterized by $\mathbf{U}_{F}\in \mathbb{R}^{2H\times d_z}$ and $\mathbf{V}_{F}\times \mathbb{R}^{d_z\times 2H}$, respectively.
The encoding and decoding processes are defined as
\begin{eqnarray}
    \boldsymbol{z}_{F}=\mathcal{G}_{F}(\boldsymbol{\varkappa}_{F})=\boldsymbol{\varkappa}_{F}\mathbf{U}_{F},\\
    \hat{\boldsymbol{\varkappa}}_{F}=\mathcal{F}_{F}(\boldsymbol{z}_{F})=\boldsymbol{z}_{F}\mathbf{V}_{F}.
\end{eqnarray}
Accordingly, the reconstructed incremental Fren{\'e}t trajectory is
\begin{equation}
    \hat{\boldsymbol{\tau}}_{F}^{\prime}=\boldsymbol{\mu}_{F}+\boldsymbol{z}_{F}\mathbf{V}_{F}.
\end{equation}
The encoder and decoder are learned offline using the following objectives:
\begin{itemize}
\item \textbf{Reconstruction Objective.}
We minimize the discrepancy between the original and reconstructed incremental Fren{\'e}t trajectories:
\begin{equation}
    \mathcal{L}_{\mathrm{rec}}=\parallel \mathcal{F}_{F}(\mathcal{G}_{F}(\boldsymbol{\varkappa}_{F}))-\boldsymbol{\varkappa}_{F}\parallel_{2}^{2}.
\end{equation}
This objective encourages the latent representation to preserve the motion information required for accurate trajectory reconstruction.

\item \textbf{Geometry-Preserving Objective.}
Because diffusion is performed in the latent space while generation quality is evaluated in the trajectory space, substantial discrepancies between their geometric scales may distort the denoising objective. 
Following OptTrajDiff~\cite{Wang2024Optimizing}, we regularize the mapping by preserving the squared trajectory norm:
\begin{equation}
    \mathcal{L}_{\mathrm{geo}}=\left( \parallel\boldsymbol{\varkappa}_{F} \parallel_{2}^{2}- \parallel \mathcal{G}_{F}(\boldsymbol{\varkappa}_{F}) \parallel_{2}^{2} \right)^{2}.
\end{equation}
This objective aligns the geometric scales of the latent representations and their corresponding incremental Fren{\'e}t trajectories.

\item \textbf{Latent-Variance Objective.}
Highly imbalanced variances across latent dimensions may destabilize diffusion training and cause the model to overemphasize dominant components. We therefore regularize the batch-wise latent standard deviation:
\begin{equation}
    \mathcal{L}_{\mathrm{var}}=\parallel \operatorname{std}(\mathcal{G}_{F}(\boldsymbol{\varkappa}_{F}))-\eta \mathbf{1}\parallel_{2}^{2},
\end{equation}
where $\operatorname{std(\cdot)}$ denotes the element-wise standard deviation over a training batch, and $\eta$ is a learnable scalar that controls the target latent scale.
\end{itemize}
The complete mapping objective is
\begin{equation}
    \mathcal{L}_{\mathrm{LM}} = \lambda_{\mathrm{rec}}\mathcal{L}_{\mathrm{rec}}+\lambda_{\mathrm{geo}}\mathcal{L}_{\mathrm{geo}}+\lambda_{\mathrm{var}}\mathcal{L}_{\mathrm{var}},
\end{equation}
where $\lambda_{\mathrm{rec}}$, $\lambda_{\mathrm{geo}}$, and $\lambda_{\mathrm{var}}$ balance reconstruction accuracy, geometric consistency, and latent-variance regularization, respectively.

After offline training, the linear encoder and decoder are frozen. 
All incremental Fren{\'e}t trajectories are then projected into the compact latent space, where the diffusion model is trained and sampled.

\subsection{Reference Route Extractor}
For each vehicle $i$, RAPID retrieve a set of feasible reference routes $\mathcal{R}_i=\{R_{i}^{j}\}_{j=1}^{K_{i}}$ from the lane graph using only its observed motion history $\boldsymbol{x}_{i}$ and map context $\boldsymbol{m}$. 
It first identify history-consistent anchor lanes based on lane occupancy and heading alignment. 
Adjacent lanes are also considered to accommodate potential lane changes, and the resulting candidates are ranked according to their distance, heading consistency, and longitudinal progress relative to the recent trajectory.

Starting from the retained anchor lanes, RAPID enumerate feasible successor sequences and construct their continuous centerlines. 
Each centerline is aligned with the final observed state, trimmed to remove segments preceding the current position, and uniformly sampled over a fixed spatial horizon. 
Routes that are strict prefixes of longer candidates are discarded, while distinct branches at intersections are preserved. 
The resulting route set provides the geometric basis for route encoding and route-aligned prior construction.

After constructing the candidate routes, RAPID assigns each candidate a history-consistency score based on the projection distances of recent observed positions to the route and the heading discrepancies between observed motion directions and local route tangents. Lower scores indicate greater consistency with the observed motion. Candidates sharing the same observed route prefix may receive identical scores, in which case ties are resolved by uniform sampling. Unless a route is explicitly specified as a control input, the highest-ranked candidate is selected as the conditioning route $R_i$. The same history-only selection procedure is applied during standard evaluation.

\subsection{Scene Encoder}
To enable the reuse of past computations through representations independent of the global spatiotemporal coordinate system, RAPID adopts the query-centric paradigm~\cite{Zhou2023Query} to encode observed agent histories and vectorized map context. 
Each agent state and map element is expressed in its local reference frame, while relative spatiotemporal relationships are embedded to preserve rotation and translation invariance. 
The resulting features are fused through factorized temporal, agent-map, and social attention, yielding context-aware scene embeddings that capture motion dynamics, road structure, and inter-agent interactions.

%\subsection{History Encoder}
\subsection{Route Encoder}
Each reference route is represented as a sequence of uniformly sampled 2D centerline points. 
A one-dimensional convolutional layer~\cite{Lea2017Temporal} first extracts local geometric patterns, after which a bidirectional long short-term memory network~\cite{Hochreiter1997Long} aggregates long-range dependencies along both directions of the route. 
The resulting representation encodes the overall geometry of the reference route and is subsequently used to condition the denoising process.

\section{Experiments}
\subsection{Additional Details of Evaluation Metrics}
% \subsubsection{Realism Metrics}
% We evaluate realism from both distributional and trajectory-level perspectives. 
% The Waymo Open Sim Agents Challenge (WOSAC) metrics~\cite{Montali2023The} serve as the primary measure of distributional realism, while displacement-based metrics are reported only as supplementary references for quantifying agreement with the logged trajectories.
\subsubsection{Realism Metrics}
\crl{We evaluate motion realism from multiple complementary perspectives.
The Waymo Open Sim Agents Challenge (WOSAC) metrics~\cite{Montali2023The} serve as the primary measures of distributional realism, covering kinematic, interactive, and map realism.
Displacement-based metrics are reported as supplementary references for quantifying agreement with the logged trajectories, while diversity metrics characterize the spatial variability of generated futures.
We further evaluate kinematic feasibility using the Waymax~\cite{Cole2023Waymax} kinematic infeasibility metric to assess compliance with explicit acceleration and steering curvature constraints.}
\paragraph{WOSAC Evaluation Metrics.}
% Following the WOSAC~\cite{Montali2023The}, we evaluate closed-loop realism using likelihood-based distribution-matching metrics. 
\crl{Following the WOSAC metrics~\cite{Montali2023The}, we evaluate motion realism in both open-loop generation and closed-loop simulation using likelihood-based distribution-matching metrics.
For open-loop generation, these metrics are computed over the jointly generated multi-vehicle futures without recursive rollouts.}
Given multiple generated rollouts, WOSAC estimates an empirical distribution for each motion feature and evaluates the likelihood of the corresponding logged observation.
We consider nine metrics across three categories. 
(1) The \textit{kinematic metrics} comprise linear speed, linear acceleration, angular velocity, and angular acceleration, capturing translational and rotational dynamics. 
(2) The \textit{interaction metrics} include distance to the nearest object, collision occurrence, and time-to-collision, measuring the realism of inter-agent interactions. 
(3) The \textit{map-based metrics} include distance to the nearest road edge and road-departure occurrence, assessing consistency with the drivable road structure.
Likelihoods are aggregated over valid agents and time steps, with higher scores indicating closer agreement between generated and real-world behavior distributions. 
The overall WOSAC score is a weighted average of the nine component metrics, with collision and road-departure assigned twice the weight of the remaining metrics to emphasize safety and map compliance.

\paragraph{Displacement Errors.}
Although displacement-based metrics do not directly measure the distributional realism of generated trajectories, we report them as supplementary references. 
For a single generated trajectory, the Average Displacement Error (ADE) is the average $\ell_2$ distance between the generated and ground-truth positions over all future time steps, while the Final Displacement Error (FDE) is their $\ell_2$ distance at the final prediction step~\cite{Lan2024Implicit}. 
Given $K$ generated trajectories, the minimum ADE (minADE) and minimum FDE (minFDE) are obtained by selecting the minimum ADE and FDE, respectively, across all generated samples~\cite{Lan2024Implicit}. The Miss Rate (MR) is the proportion of cases in which the minimum endpoint displacement exceeds a predefined threshold $\beta$. Lower values indicate closer agreement with the logged trajectory~\cite{Lan2024Implicit}.

\textbf{Diversity Metrics.}
\crl{To characterize the spatial diversity of generated futures beyond displacement-based accuracy, we report Pairwise Diversity (PD) and Endpoint Diversity (ED).}

\crl{
Given a set of $K$ generated future trajectories $\{\hat{\boldsymbol{y}}^{(k)}_{1:T}\}_{k=1}^{K}$, PD measures the average pairwise Euclidean distance between trajectories over the prediction horizon, while ED measures the average pairwise Euclidean distance between their endpoints:
\begin{equation}
    \mathrm{PD} = \frac{2}{K(K-1)T}
    \sum_{i<j}\sum_{t=1}^{T}
    \left\|
    \hat{\boldsymbol{y}}^{(i)}_t -
    \hat{\boldsymbol{y}}^{(j)}_t
    \right\|_2,
\end{equation}
\begin{equation}
    \mathrm{ED} =
    \frac{2}{K(K-1)}
    \sum_{i<j}
    \left\|
    \hat{\boldsymbol{p}}^{(i)}_T -
    \hat{\boldsymbol{p}}^{(j)}_T
    \right\|_2.
\end{equation}
Both metrics are measured in meters and computed exclusively from generated trajectories, without reference to the logged future.
Higher values indicate greater spatial diversity, although diversity alone does not guarantee motion realism or topology compliance.}

\crl{For both methods, we use $K=6$ samples and a common prediction
horizon of $T=60$ future steps.
For RAPID, we compute both metrics using the first six trajectories
in generation order for each reference route and uniformly average
the resulting route-level scores for each agent.
Thus, the reported diversity reflects motion variability conditioned
on individual reference routes rather than variability across routes.
For OptTrajDiff, both metrics are computed directly from its six
generated trajectories per agent.
We report the mean scores over the same set of matched scenario--agent pairs for both methods.}

\subsubsection{Kinematic Feasibility.}
\crl{While the WOSAC kinematic metrics evaluate distributional agreement with real-world motion, they do not explicitly assess whether individual vehicle transitions satisfy kinematic constraints.
To complement these metrics, we adopt the kinematic infeasibility metric from Waymax~\cite{Cole2023Waymax}, which estimates the required acceleration and steering curvature between consecutive vehicle states using inverse vehicle dynamics.
A transition is considered infeasible if either quantity exceeds its prescribed magnitude bound.
We report the complement of the aggregated kinematic infeasibility score as the Kinematic Feasibility Rate (KFR), with higher values indicating better compliance with vehicle kinematic constraints.}

\subsubsection{Topology Compliance Metrics}
% We evaluate topology compliance from both geometric and connectivity perspectives. 
% Specifically, Off-Road Rate (ORR) measures whether generated trajectories remain within the drivable area, whereas Road Compliance Rate (RCR) evaluates whether they follow topologically reachable lane sequences~\cite{Lan2026Controllable}.
\crl{We evaluate topology compliance independently of the conditioning route from both geometric and connectivity perspectives.
Specifically, the Off-Road Rate (ORR) evaluates geometric feasibility with respect to the drivable area, whereas the Road Compliance Rate
(RCR) assesses topological reachability with respect to the lane-connectivity graph.
Unlike the Control Success Rate (CSR), neither ORR nor RCR requires the generated trajectory to follow the specified reference route.
This distinction allows us to assess road feasibility independently of route-control adherence.}
\paragraph{Off-Road Rate.}
The ORR measures the proportion of generated trajectories that violate the drivable-area constraint. A trajectory is considered off-road if any future point lies outside the drivable area. ORR is computed as the fraction of off-road trajectories among all generated trajectories, with lower values indicating better map compliance.

\paragraph{Road Compliance Rate.}
The RCR measures whether generated trajectories remain on lanes topologically reachable from the lane containing the final observed position. Each future point is associated with a lane, and a trajectory is considered non-compliant if any point lies on an unreachable lane according to the lane-connectivity graph. RCR is the proportion of trajectories containing no unreachable-lane points, with higher values indicating better topological consistency.

\subsubsection{Controllability and Efficiency Metrics}
We evaluate both the accuracy of route-conditioned control and the computational efficiency of scenario generation. 
Control Success Rate (CSR) measures adherence to the specified route, while generation latency quantifies the inference time required to produce future trajectories~\cite{Lan2026Controllable}.
\paragraph{Control Success Rate.}
The Control Success Rate (CSR) measures whether generated trajectories follow the specified route. A trajectory is considered successful if all future points are associated with lanes belonging to the target route; otherwise, it is unsuccessful. CSR is the proportion of successful trajectories, with higher values indicating more accurate route-conditioned control.

\paragraph{Generation Latency.}
Generation Latency (GT) measures the wall-clock time required to generate the complete future trajectories of a scene. We report the average latency across all evaluated scenarios under identical hardware and inference settings, with lower values indicating greater efficiency.

% \subsection{Experimental Design}
% We conduct five groups of experiments to address the research questions introduced in the main paper. Unless otherwise specified, all methods use identical observation and prediction horizons and generate the same number of samples for fair comparison.
\subsection{Experimental Design}
\crl{We conduct experiments to address five main research questions (RQs) introduced in the main paper and four supplementary research questions (SRQs) that further investigate the methodological properties, applicability, and performance stability of RAPID.}
Unless otherwise specified, all methods use identical observation and prediction horizons and generate the same number of samples for fair comparison.

\subsubsection{RQ1: Realistic and Topology-Aware Generation}
We evaluate whether RAPID can generate realistic and topology-aware multi-vehicle scenarios by comparing it with four representative baselines: OptTrajDiff~\cite{Wang2024Optimizing}, VBD~\cite{Huang2026Versatile}, CMG-DMC~\cite{Wang2025Controllable}, and SMART~\cite{Wu2024SMART}. 
All methods are evaluated on the Argoverse 2 validation set.
% The quantitative evaluation covers kinematic realism, map compliance, displacement accuracy, \crl{trajectory diversity and kinematic feasibility}. 
The quantitative evaluation covers kinematic realism, topology compliance, displacement accuracy, \crl{interaction and map realism, motion diversity, and kinematic feasibility}.
Following WOSAC, kinematic realism is assessed through the distributional similarity of linear speed, linear acceleration, angular velocity, and angular acceleration~\cite{Montali2023The}.
Map compliance is measured using the off-road rate and road-compliance rate, while minADE and minFDE are computed from the best trajectory among the generated samples. 
\crl{Trajectory diversity is assessed using pairwise diversity and endpoint diversity to characterize the spatial variability of generated futures.
Kinematic feasibility is evaluated using the Waymax-based Kinematic Feasibility Rate (KFR), which measures compliance with explicit acceleration and steering curvature constraints.}
We further provide qualitative comparisons in representative intersections and complex road structures to examine motion smoothness, interaction plausibility, and consistency with lane topology.
% Together, these experiments assess whether RAPID preserves realistic driving dynamics while reducing map-infeasible and topologically inconsistent behaviors.
\crl{Together, these experiments assess whether RAPID can generate realistic, diverse, and kinematically feasible vehicle motions while preserving consistency with the underlying road topology.}
         
% \subsubsection{RQ2: Cross-Dataset Generalization}
% We evaluate cross-dataset generalization by training all models on Argoverse~2 and directly testing them on WOMD without fine-tuning. Using the same kinematic realism, map compliance, and displacement metrics as in RQ1, this experiment assesses zero-shot transfer performance.
\subsubsection{RQ2: Cross-Dataset Generalization}
We evaluate cross-dataset generalization by training all models on Argoverse~2 and directly testing them on WOMD without fine-tuning.
\crl{Using the same kinematic realism, topology compliance, displacement accuracy, interaction realism, map realism, and motion diversity metrics as in RQ1, this experiment assesses zero-shot transfer performance across different traffic environments.}

\subsubsection{RQ3: Balanced Route-Conditioned Control}
We compare RAPID with OptTrajDiff~\cite{Wang2024Optimizing}, VBD~\cite{Huang2026Versatile}, and CMG-DMC~\cite{Wang2025Controllable} in route-conditioned controllability and inference efficiency. SMART~\cite{Wu2024SMART} is excluded because it lacks an explicit control interface. 
For OptTrajDiff and VBD, we evaluate both their native goal-guided versions and route-guided variants using the same route conditions as RAPID. 
For CMG-DMC, the semantic mode corresponding to the target route is used. 
This setup contrasts explicit lane-sequence control with endpoint- and mode-level control.
We report control success rate, off-road rate, and generation latency under identical hardware and sampling settings, supplemented by qualitative comparisons under the same route specifications.

\subsubsection{RQ4: Ablation Study}
We conduct controlled ablations on the incremental Fren{\'e}t latent representation and route-informed Gaussian prior. 
First, we replace the incremental Fren{\'e}t representation with Cartesian and absolute Fren{\'e}t counterparts while keeping the remaining architecture unchanged. 
This comparison evaluates their effects on kinematic realism, map compliance, and route following. 
Second, we replace the route-informed prior with a standard Gaussian prior and the predictor-based prior used in OptTrajDiff~\cite{Wang2024Optimizing}, assessing the impact of route-aligned initialization on sampling efficiency and generation quality. 
We further combine both components to examine their complementary benefits.

\subsubsection{RQ5: Versatile Generation Applications}
We evaluate RAPID on two downstream applications: closed-loop simulation and predictor-targeted hard-case generation. 
In closed-loop simulation, RAPID repeatedly observes the updated scene, generates multi-agent trajectories, executes the next motion segment, and reselects routes from the updated history and map without accessing future states. 
We compare methods using overall realism, kinematic, interaction, and map-compliance metrics, supplemented by qualitative long-horizon rollouts.
For predictor-targeted generation, we identify feasible routes associated with large errors of a target predictor and condition RAPID on these routes. 
We compare prediction performance on original and generated cases using minADE, minFDE, and miss rate. Performance degradation indicates predictor-specific difficulty under the evaluated protocol, but does not establish safety criticality, cross-model transferability, or robustness gains from retraining.
\crl{We additionally evaluate kinematic feasibility during recursive rollouts using the Waymax-based KFR.}

\subsubsection{\crl{Supplementary Research Questions}}

\crl{Beyond the five main research questions, we conduct additional analyses to further examine RAPID's representation fidelity, reference-route dependence, applicability to challenging driving scenarios, and performance stability.
Specifically, we address the following four supplementary research questions (SRQs):}

\begin{itemize}
    \item \crl{\textbf{SRQ1:} How effectively does the compact Frenét latent representation preserve trajectory information?}
    \item \crl{\textbf{SRQ2:} How accurately does RAPID select reference routes, and how does route selection affect displacement accuracy?}
    \item \crl{\textbf{SRQ3:} How well does RAPID perform under challenging road geometries and complex lateral maneuvers?}
    \item \crl{\textbf{SRQ4:} How stable are RAPID's performance improvements across independent random seeds?}
\end{itemize}

\subsection{Route-Aligned Motion Prototype Construction}
\label{app:route_motion_prototypes}
To approximate the route-conditioned marginal motion distribution, RAPID constructs lightweight trajectory prototypes from the observed history and reference route. The history provides the current motion state, while the route defines the future geometric basis. Longitudinal and lateral motion patterns are independently sampled in the route-relative Fren{\'e}t frame and combined into diverse route-consistent trajectories.

\paragraph{Longitudinal Motion Sampling.}
For each vehicle, we project the final observed state onto the reference route and estimate its initial longitudinal speed from recent history. We then generate constant-acceleration, constant-velocity, and constant-deceleration profiles, constraining speed to remain non-negative. Propagating these profiles along the route yields diverse route-aligned longitudinal motions.

\paragraph{Lateral Motion Sampling.}
We sample target lateral offsets relative to the reference route and linearly interpolate from the final observed offset over the prediction horizon. The sampled profiles include zero offset for nominal route following and nonzero offsets for alternative lateral tendencies, producing smooth lateral variations.
 
\paragraph{Prototype Composition.}
Each longitudinal profile is combined with each lateral profile, yielding $L=KM$ route-aligned prototypes from $K$ longitudinal and $M$ lateral profiles. Each prototype is represented by longitudinal increments and lateral offsets, with the reference route defining its Cartesian geometry.

The prototypes are then projected into the normalized Fren{\'e}t latent space. Their empirical mean and element-wise standard deviation parameterize the route-informed Gaussian prior. Rather than predicting exact futures, they provide lightweight support samples that capture route-consistent variations conditioned on the selected route and observed motion state.

\begin{table*}[t]
    \centering
    \small
    \begin{tabular}{cccccccccc}
        \toprule
        \multirow{3}{*}{Method} & \multicolumn{7}{c}{Realism} & \multicolumn{2}{c}{Topology Compliance} \\
        \cmidrule(lr){2-8}\cmidrule(lr){9-10}
        & \multicolumn{5}{c}{Kinematic Metric ($\uparrow$)} & \multirow{1}{*}{minADE} & \multirow{1}{*}{minFDE} & \multirow{1}{*}{ORR} & \multirow{1}{*}{RCR} \\
        \cmidrule{2-6}
         & Overall & Linear Speed & Linear Acc. & Angular Speed & Angular Acc.  & ($\downarrow$) & ($\downarrow$) & (\% $\downarrow$) & (\% $\uparrow$)\\
        \midrule
        \multicolumn{10}{c}{\textit{Testing Performance on Argoverse 2 Validation Set}} \\
        \midrule
        SMART & 0.408 & 0.440 & 0.235 & 0.501 & 0.456 & 4.224 & 7.229 & \underline{1.434} & \underline{97.569}  \\
        \midrule
        OptTrajDiff & \underline{0.442} & \underline{0.472} & \underline{0.330} & \underline{0.503} & 0.465 & \textbf{2.283} & \textbf{5.907} & 1.507 & 97.533 \\
        \midrule
        VBD & 0.404 & 0.419 & 0.289 & 0.462 & 0.445 & 3.720 & 8.903 & 5.230 & 94.014  \\
        \midrule
        CMG-DMC & 0.367 &  0.310 & 0.241 & 0.442 & \underline{0.475} & 5.269 & 14.486 & 17.856 & 80.345 \\
        \midrule
        Ours & \textbf{0.507} & \textbf{0.618} & \textbf{0.386} & \textbf{0.539} & \textbf{0.487} & \underline{2.492} & \underline{6.452} & \textbf{0.169} & \textbf{99.775} \\
        \midrule
        \multicolumn{10}{c}{\textit{Cross-dataset Generalization Performance on WOMD Validation Set}} \\
        \midrule
        SMART & 0.428 & 0.468 & 0.269 & \textbf{0.523} & 0.453 & 6.629 & 8.278 & 14.948 & 83.491  \\
        \midrule
        OptTrajDiff & \underline{0.468} & \underline{0.473} & \underline{0.425} & \textbf{0.523} & 0.453 & \textbf{1.378} & \underline{3.577} & \underline{13.377} & \underline{85.738} \\
        \midrule
        VBD & 0.326 & 0.186 & 0.314 & 0.415 & 0.389  & 8.351 & 18.158 & 32.988 & 61.423 \\
        \midrule
        CMG-DMC & 0.376 & 0.311 & 0.352 & 0.383 & \underline{0.459} & 2.895 & 7.996 & 35.776 & 53.015 \\
        \midrule
        Ours & \textbf{0.477} & \textbf{0.484} & \textbf{0.427} & \underline{0.522} & \textbf{0.476} & \underline{1.714} & \textbf{3.362}  & \textbf{0.815} & \textbf{99.144} \\
         \bottomrule
    \end{tabular}
    \caption{Quantitative comparison of RAPID with baseline methods on the Argoverse 2 and WOMD datasets.}
    \label{tab:open_loop_eva}
\end{table*}

\subsection{Route Guidance Objective for OptTrajDiff and VBD}
\label{app:route_guidance}
To enable route-level control for OptTrajDiff~\cite{Wang2024Optimizing} and VBD~\cite{Huang2026Versatile}, we apply the same differentiable route-guidance objective during inference. 
Given a generated trajectory and a target reference route, the guidance cost is defined as
\begin{equation}
	\begin{aligned}
		J_{\mathrm{route}}
		={}&
		\lambda_{\mathrm{dev}}J_{\mathrm{dev}}
		+\lambda_{\mathrm{goal}}J_{\mathrm{goal}}
		\\
		&+
		\lambda_{\mathrm{heading}}J_{\mathrm{heading}}
		+\lambda_{\mathrm{progress}}J_{\mathrm{progress}}.
	\end{aligned}
\end{equation}

The route-deviation term $J_{\mathrm{dev}}$ penalizes the distance between generated trajectory points and the reference route. 
To maintain differentiability, distances to route segments are aggregated through soft association rather than hard nearest-neighbor matching. 
The route-goal term $J_{\mathrm{goal}}$ encourages the generated endpoint to approach a target position obtained by advancing along the route according to the agent's estimated historical speed. 
The heading term $J_{\mathrm{heading}}$ aligns the generated motion direction with the local route direction, while the optional progress term $J_{\mathrm{progress}}$ penalizes backward motion along the route.
In practice, we set $\lambda_{\mathrm{dev}}=1.0$, $\lambda_{\mathrm{goal}}=1.0$, $\lambda_{\mathrm{heading}}=0.2$, and $\lambda_{\mathrm{progress}}=0.05$. For a fair comparison, we use the same objective and hyperparameters for both OptTrajDiff and VBD.

\subsubsection{Reference-Route Selection Protocol}
During training, candidate routes are constructed from the observed history and map context. The candidate that best matches the logged future trajectory is selected as the conditioning route, providing route-level supervision for learning future longitudinal and lateral motion. The logged future is used only for route assignment and is not provided to the generative model.

For standard open-loop evaluation (RQ1 and RQ2) and the ablation study (RQ4), future information is unavailable. 
RAPID therefore selects the highest-ranked candidate based on its consistency with the observed positions and headings. For route-controlled evaluation (RQ3), a target route is explicitly selected from the candidate set and shared across all compared methods.

\subsection{Implementation Details}
We implement RAPID in PyTorch Lightning and train it on the Argoverse 2 Motion Forecasting dataset. 
Route features are encoded using a single-layer LSTM with a 64-dimensional embedding, while future trajectories are projected into a 10-dimensional Fren{\'e}t latent space. 
The diffusion process comprises 100 steps with a linear noise schedule ranging from $10^{-4}$ to $0.05$. 
% During inference, we adopt DDIM sampling with a stride of 10 and generate six trajectory samples per agent.
\crl{During inference, we adopt DDIM sampling with a stride of 10 and generate six trajectory samples per agent in each inference run.
These samples are used to compute best-of-six displacement metrics, while WOSAC-based metrics are computed using a separate 32-rollout evaluation protocol.}
RAPID is trained for 64 epochs with a batch size of 32 using AdamW~\cite{Ilya2019Decoupled}. 
The initial learning rate and weight decay are set to $5\times10^{-3}$ and $10^{-4}$, respectively, with cosine annealing applied to the learning rate.

All experiments were conducted on an Ubuntu 20.04 server equipped with 512,GB of RAM, an AMD EPYC 9654 CPU, and three NVIDIA A800 GPUs. The models were implemented in Python, and each training or evaluation run used a single GPU and a single execution thread.

% \subsection{Sampling and Evaluation Protocol}
% \crl{We distinguish between trajectory-level sampling for displacement metrics and scene-level sampling for WOSAC-based metrics.
% For displacement evaluation, we generate six candidate trajectories per agent and compute minADE and minFDE over these six samples.
% For open-loop WOSAC evaluation, we independently perform scene generation 32 times and randomly select one of the six joint trajectory samples in each run to construct a stochastic scene realization.
% For closed-loop WOSAC evaluation, we perform 32 independent recursive rollouts, repeatedly generating future trajectories conditioned on the updated scene states.
% The WOSAC kinematic, interactive, and map metrics are computed over the resulting 32 scene rollouts in both settings.}

\subsection{Additional Experimental Result}

\begin{figure*}[t]
    \centering
    \includegraphics[width=1.0\linewidth]{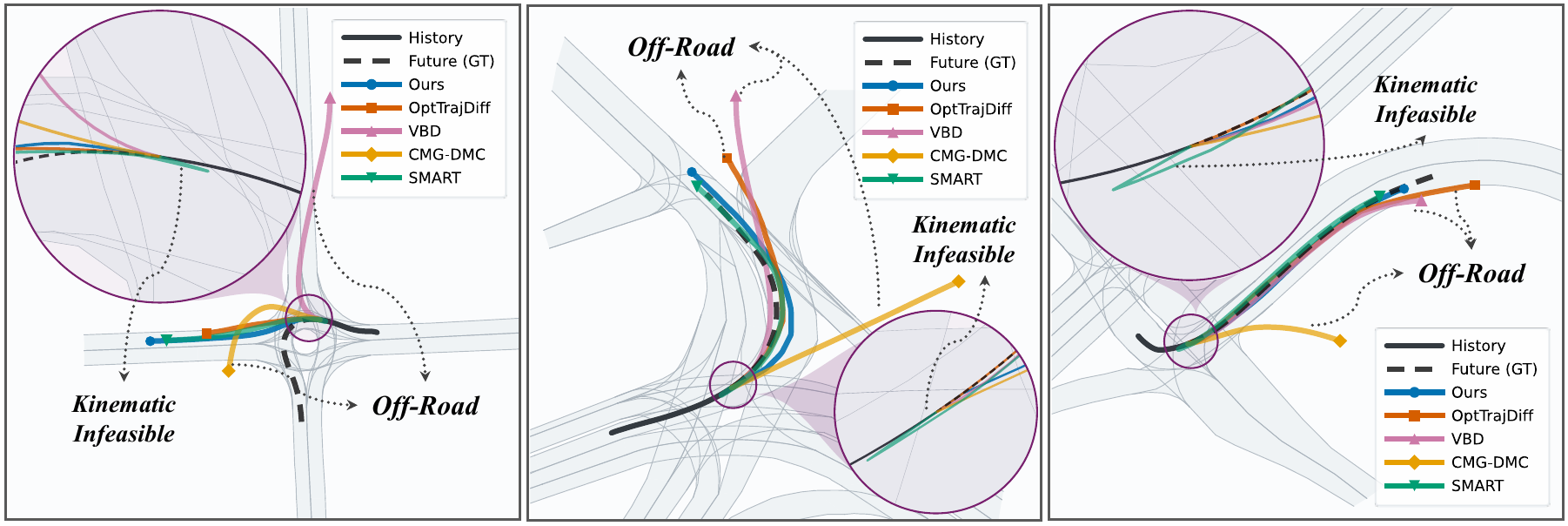}
    \caption{Additional qualitative comparisons of trajectories generated by different methods. For clarity, only one vehicle is shown in each scenario.}
    \label{fig:appendix_open_loop}
\end{figure*}

\subsubsection{Additional Results and Analysis for RQ1}
\crl{We provide additional quantitative and qualitative evaluations of RAPID on the Argoverse~2 validation set from complementary perspectives, including kinematic realism, topology compliance, displacement accuracy, interaction realism, motion diversity, and kinematic feasibility.}

\paragraph{Kinematic Realism and Topology Compliance.}
% Table~\ref{tab:open_loop_eva} reports the component-wise kinematic metrics on the Argoverse~2 validation set. RAPID achieves the best performance across all four components, improving linear speed by 30.9\% (0.618 vs.\ 0.472), linear acceleration by 17.0\% (0.386 vs.\ 0.330), angular velocity by 7.2\% (0.539 vs.\ 0.503), and angular acceleration by 2.5\% (0.487 vs.\ 0.475) over the strongest baseline for each metric. 
% These results demonstrate better agreement with both translational and rotational motion distributions.
% RAPID also achieves the lowest ORR of 0.169\% and the highest RCR of 99.775\%, while retaining the second-best minADE and minFDE. This indicates that improved kinematic realism does not compromise topology compliance. 
% Although OptTrajDiff yields lower displacement errors, it performs worse in both kinematic realism and topology compliance.

\crl{Table~\ref{tab:open_loop_eva} reports the component-wise kinematic metrics on the Argoverse~2 validation set.
RAPID achieves the best performance across all four components, improving linear speed by 30.9\% (0.618 vs.\ 0.472), linear acceleration by 17.0\% (0.386 vs.\ 0.330), angular velocity by 7.2\% (0.539 vs.\ 0.503), and angular acceleration by 2.5\% (0.487 vs.\ 0.475) over the strongest baseline for each metric.
These results demonstrate better agreement with both translational and rotational motion distributions.
RAPID also achieves the lowest ORR of 0.169\% and the highest RCR of 99.775\%, while retaining the second-best minADE and minFDE.
Although OptTrajDiff yields lower displacement errors, it performs worse in both kinematic realism and topology compliance.
These results highlight RAPID's ability to preserve realistic motion distributions and road topology while maintaining competitive displacement accuracy.}

% Figure~\ref{fig:appendix_open_loop} provides additional qualitative comparisons on complex road structures. RAPID generates smooth trajectories that remain aligned with road geometry and continuous with the observed history, whereas several baselines exhibit off-road deviations or kinematically infeasible motions, particularly at intersections and curved segments. These observations are consistent with the quantitative results.

\paragraph{\crl{Interaction and Map Realism.}}
\crl{While kinematic realism and topology compliance primarily characterize individual vehicle motions and their consistency with road structure, they do not explicitly assess the interaction quality among jointly generated vehicles.
We therefore further evaluate open-loop generation using the interactive, map, and meta-realism metrics from WOSAC.
As shown in Table~\ref{tab:open_loop_wosac}, RAPID achieves the highest meta-realism score of 0.753, outperforming the strongest baseline by 6.2\%.
It also achieves the second-highest interactive score of 0.920 and the joint-highest collision and distance-to-object scores of 0.917 and 0.985, respectively.
Furthermore, RAPID obtains the highest aggregate map score of 0.886.
These results indicate that RAPID maintains competitive multi-vehicle interaction realism while achieving superior aggregate map realism.}

\begin{table*}[htbp]
    \centering
    \color{black}
    \begin{tabular}{ccccccccc}
        \toprule
        \multirow{3}{*}{Method} & Meta ($\uparrow$) & \multicolumn{4}{c}{Interactive Metric ($\uparrow$)} & \multicolumn{3}{c}{Map Metric ($\uparrow$)} \\
        \cmidrule(lr){3-6}\cmidrule(lr){7-9}
        & Realism & Overall & \makecell[c]{Dist. To\\Object} & Collision & TTC & Overall & \makecell[c]{Dist. To\\Road Edge} & Offroad \\
        \midrule
        \multicolumn{9}{c}{\textit{Testing Performance on Argoverse 2}} \\
        \midrule
        SMART & 0.650 & 0.756 & 0.417 & 0.836 & \underline{0.937} & 0.854 & 0.733 & \underline{0.914} \\
        OptTrajDiff & 0.672 & 0.779 & \underline{0.454} & \underline{0.860} & \textbf{0.942} & \underline{0.859} & 0.748 & \textbf{0.915} \\
        VBD & \underline{0.709} & \textbf{0.938} & \textbf{0.985} & \textbf{0.917} & 0.932 & 0.836 & \underline{0.768} & 0.870 \\
        CMG-DMC & 0.587 & 0.686 & 0.392 & 0.723 & 0.905 & 0.771 & 0.674 & 0.820 \\
        Ours & \textbf{0.753} & \underline{0.920} & \textbf{0.985} & \textbf{0.917} & 0.863 & \textbf{0.886} & \textbf{0.829} & \underline{0.914} \\
        \midrule
        \multicolumn{9}{c}{\textit{Cross-dataset Generalization on WOMD}} \\
        \midrule
        SMART & 0.624 & 0.767 & 0.442 & 0.831 & \underline{0.964} & 0.716 & \underline{0.718} & 0.715 \\
        OptTrajDiff & \textbf{0.661} & \textbf{0.803} & \textbf{0.514} & \textbf{0.864} & \textbf{0.969} & \underline{0.754} & \textbf{0.739} & \underline{0.762} \\
        VBD & 0.515 & 0.628 & 0.369 & 0.620 & 0.902 & 0.637 & 0.674 & 0.619 \\
        CMG-DMC & 0.562 & 0.687 & 0.435 & 0.693 & 0.925 & 0.665 & 0.687 & 0.654 \\
        Ours & \underline{0.660} & \underline{0.782} & \underline{0.481} & \underline{0.842} & 0.962 & \textbf{0.767} & 0.707 & \textbf{0.797} \\
        \bottomrule
    \end{tabular}
    \caption{\crl{Open-loop evaluation of interaction and map realism
    on Argoverse~2 and WOMD using WOSAC metrics.
    Bold and underline indicate the best and second-best performance, respectively.}}
    \label{tab:open_loop_wosac}
\end{table*}

\paragraph{\crl{Motion Diversity.}}
\crl{Although displacement-based metrics quantify agreement with the logged future, they do not directly characterize the diversity of generated motion patterns.
To further assess RAPID's multimodal generation capability, we compare its pairwise diversity (PD) and endpoint diversity (ED) with those of OptTrajDiff.
As shown in Table~\ref{tab:motion_diversity}, RAPID improves PD and ED by 73.9\% and 76.5\%, respectively, on Argoverse~2.
Notably, these improvements are achieved when diversity is measured among trajectories conditioned on the same reference route, without accounting for variations across different routes.
Together with its strong topology compliance, these results indicate that RAPID generates diverse future motions within individual route conditions while maintaining consistency with the underlying road structure.}
% \subsubsection{\crl{Additional Evaluation of Motion Diversity}}

% \crl{Although displacement-based metrics quantify agreement with the logged future, they do not directly characterize the diversity of generated motion patterns.
% To further assess RAPID's multimodal generation capability, we compare its trajectory diversity with that of OptTrajDiff, which achieves competitive displacement accuracy on both Argoverse~2 and WOMD.
% We report pairwise diversity and endpoint diversity under the same open-loop evaluation protocols as in RQ1 and RQ2.}

% \crl{As shown in Table~\ref{tab:motion_diversity}, RAPID achieves substantially higher motion diversity than OptTrajDiff on both datasets. 
% On Argoverse~2, RAPID improves PD and ED by $73.9\%$ and $76.5\%$, respectively, with corresponding improvements of $64.2\%$ and $51.6\%$ on WOMD.
% Notably, RAPID achieves these improvements even when diversity is measured among trajectories conditioned on the same reference route, without accounting for variations across different routes.
% These results indicate that route conditioning does not necessarily restrict motion diversity, and that RAPID can generate diverse future motions within individual route conditions while maintaining strong topology compliance.
% This further highlights the importance of evaluating motion diversity alongside displacement accuracy when assessing multimodal generation quality.}

\begin{table}[t]
    \centering
    \color{black}
    \begin{tabular}{cccc}
        \toprule
        Dataset & Method & PD ($m$) $\uparrow$ & ED ($m$) $\uparrow$ \\
        \midrule
        \multirow{2}{*}{Argoverse 2}
        & OptTrajDiff & 1.073 & 2.864 \\
        & Ours & \textbf{1.866} & \textbf{5.055} \\
        \midrule
        \multirow{2}{*}{WOMD}
        & OptTrajDiff & 1.596 & 4.118 \\
        & Ours & \textbf{2.620} & \textbf{6.241} \\
        \bottomrule
    \end{tabular}
    \caption{\crl{Comparison of motion diversity on Argoverse~2 and WOMD. PD and ED denote pairwise and endpoint diversity, respectively. RAPID reports within-route diversity averaged across reference routes. Bold indicates the highest diversity.}}
    \label{tab:motion_diversity}
\end{table}

\begin{table}[t]
    \centering
    \color{black}
    \begin{tabular}{ccc}
        \toprule
        Method & Open-loop (\% $\uparrow$) & Closed-loop (\% $\uparrow$) \\
        \midrule
        GT (ref.) & 86.4 & 86.4 \\
        \midrule
        SMART & \underline{27.2} & 43.4 \\
        OptTrajDiff & 24.8 & \textbf{75.4} \\
        Ours & \textbf{67.6} & \underline{74.0} \\
        \bottomrule
    \end{tabular}
     \caption{\crl{Evaluation of kinematic feasibility on Argoverse~2 under open-loop and closed-loop settings.
    GT denotes logged ground-truth trajectories and serves as a reference.
    Bold and underline indicate the best and second-best performance among generation methods, respectively.}}
    \label{tab:kinematic_feasibility}
\end{table}

\paragraph{\crl{Kinematic Feasibility.}}
\crl{Distributional kinematic realism does not necessarily guarantee compliance with explicit vehicle kinematic constraints.
To complement the WOSAC-based evaluation, we compare RAPID with SMART and OptTrajDiff using the Waymax-based Kinematic Feasibility Rate (KFR), with logged trajectories serving as a reference.
As shown in Table~\ref{tab:kinematic_feasibility}, RAPID achieves the highest open-loop KFR of 67.6\%, substantially outperforming SMART and OptTrajDiff, which achieve 27.2\% and 24.8\%, respectively.
These results provide additional evidence of RAPID's ability to generate kinematically feasible vehicle motions.
Nevertheless, the remaining gap relative to logged trajectories (86.4\%) highlights the potential for further improvements through explicit kinematic constraints.}

\paragraph{Qualitative Results.}
Figure~\ref{fig:appendix_open_loop} provides additional qualitative comparisons on complex road structures.
RAPID generates smooth trajectories that remain aligned with road geometry and continuous with the observed history, whereas several baselines exhibit off-road deviations or irregular motion patterns, particularly at intersections and curved segments.
These observations are consistent with the quantitative results, further illustrating RAPID's ability to generate realistic and topology-consistent vehicle motions.

\subsubsection{Additional Results and Analysis for RQ2}

\paragraph{Kinematic Realism and Topology Compliance.}
Table~\ref{tab:open_loop_eva} reports the component-wise results on the WOMD validation set.
RAPID achieves the best scores for linear speed, linear acceleration, and angular acceleration, with improvements of 2.3\%, 0.5\%, and 3.7\% over the strongest baseline for each metric.
It also attains the second-best angular-velocity score of 0.522, closely matching the best result of 0.523, and achieves the highest aggregate kinematic score of 0.477.
RAPID further obtains the lowest ORR of 0.815\%, the highest RCR of 99.144\%, the best minFDE of 3.362, and the second-best minADE of 1.714.
These results demonstrate strong zero-shot transfer from Argoverse~2 to WOMD, with competitive motion realism and displacement accuracy and substantially improved topology compliance.

\paragraph{\crl{Interaction and Map Realism.}}
\crl{As shown in Table~\ref{tab:open_loop_wosac}, RAPID achieves a meta-realism score of 0.660, closely matching the best score of 0.661 achieved by OptTrajDiff.
It also attains the second-highest interactive and collision scores of 0.782 and 0.842, respectively, while achieving the highest aggregate map score of 0.767.
These results further support RAPID's ability to preserve competitive interaction realism and strong map realism under cross-dataset distribution shifts.}

\paragraph{\crl{Motion Diversity.}}
\crl{Table~\ref{tab:motion_diversity} shows that RAPID maintains higher motion diversity than OptTrajDiff under zero-shot evaluation on WOMD, improving PD and ED by 64.2\% and 51.6\%, respectively.
These results indicate that RAPID retains its within-route motion diversity when transferred to unseen traffic environments.}

\subsubsection{Additional Qualitative Results for RQ3}
\begin{figure*}[!htbp]
    \centering
    \includegraphics[width=1.0\linewidth]{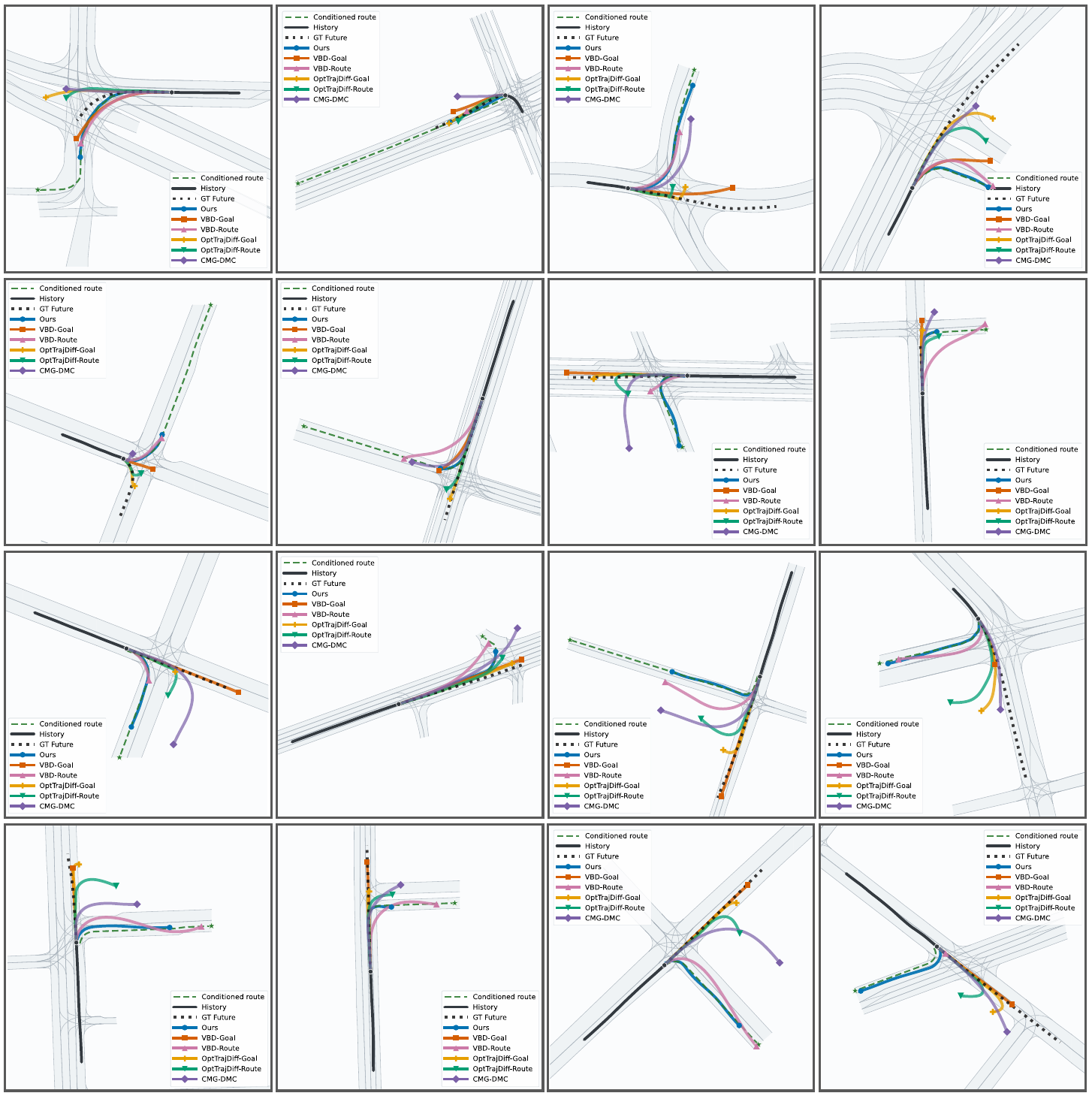}
    \caption{Additional qualitative comparisons of controllable trajectory generation across different methods.}
    \label{fig:appendix_controllable_gen}
\end{figure*}

Figure~\ref{fig:appendix_controllable_gen} presents additional comparisons across diverse intersections and branching roads. RAPID consistently generates smooth trajectories that follow the specified routes and connect continuously with the observed history. In contrast, goal-guided baselines may reach the target region via different lane sequences, while route-guided baselines often deviate from the conditioned routes or select inconsistent branches. 
These results qualitatively support the more consistent route-conditioned control achieved by RAPID.

\begin{table*}[t]
    \centering
    \color{black}
    
    \begin{tabular}{ccccccc}
        \toprule
        Method & Kin. $\uparrow$ & minADE $\downarrow$ & minFDE $\downarrow$ & ORR (\% $\downarrow$) & RCR (\% $\uparrow$) & CSR (\% $\uparrow$) \\
        \midrule
        Motion Prototypes Only & 0.390 & 3.830 & 8.510 & 6.085 & 93.366 & \textbf{99.973} \\
        Route-Informed Prior Only & 0.337 & 5.198 & 8.382 & 16.865 & 81.648 & 84.817 \\
        \midrule
        Full RAPID & \textbf{0.507} & \textbf{2.492} & \textbf{6.452} & \textbf{0.169} & \textbf{99.775} & 94.729 \\
        \bottomrule
    \end{tabular}
    \caption{\crl{Contribution of learned diffusion-based refinement on the Argoverse~2 validation set.
    Bold indicates the best performance.}}
    \label{tab:denoiser_ablation}
\end{table*}

\begin{table*}[t]
    \centering
    \color{black}
    
    \begin{tabular}{cccccc}
        \toprule
        Setting & Kin. $\uparrow$ & minADE $\downarrow$ & minFDE $\downarrow$ & ORR (\% $\downarrow$) & RCR (\% $\uparrow$) \\
        \midrule
        w/o RC & 0.41 & \underline{1.9} & \underline{4.6} & 13.7 & 84.9 \\
        w/o JD & \underline{0.42} & \textbf{1.5} & \textbf{3.7} & \underline{10.7} & \underline{88.0} \\
        Full RAPID & \textbf{0.51} & 2.5 & 6.5 & \textbf{0.17} & \textbf{99.8} \\
        \bottomrule
    \end{tabular}
    \caption{\crl{Effects of route conditioning (RC) and joint denoising (JD) on generation quality on Argoverse~2.
    Bold and underline indicate the best and second-best performance, respectively.}}
    \label{tab:rc_jd_ablation}
\end{table*}

\subsubsection{\crl{Additional Results and Analysis for RQ4}}

\crl{Beyond the ablations of trajectory representation and initialization prior in the main paper, we further investigate the contribution of learned diffusion-based refinement, the effects of route conditioning and joint denoising, and the sensitivity of RAPID to prior variance.
All experiments are conducted on the Argoverse~2 validation set.}

\paragraph{\crl{Contribution of Learned Diffusion-Based Refinement.}}
\crl{RAPID constructs lightweight route-aligned motion prototypes to provide an informative initialization for the reverse diffusion process.
To distinguish the contribution of these handcrafted prototypes from that of learned diffusion-based refinement, we introduce two diagnostic variants:}

\begin{itemize}
    \item \crl{\textbf{Motion Prototypes Only:} We uniformly sample six online route-aligned motion prototypes and directly decode them into trajectories without diffusion-based refinement.}
    \item \crl{\textbf{Route-Informed Prior Only:} We retain the route-informed (RI) Gaussian prior but remove the reverse diffusion process, directly decoding latent samples drawn from the prior into trajectories.}
\end{itemize}

\crl{As shown in Table~\ref{tab:denoiser_ablation}, both diagnostic variants substantially underperform full RAPID in kinematic realism, displacement accuracy, and topology compliance.
Although Motion Prototypes Only achieves a high CSR of $99.973\%$, it obtains a kinematic score of only 0.390, a minADE of 3.830~m, and an ORR of $6.085\%$, indicating that route adherence alone is insufficient for realistic and map-compliant generation.
Route-Informed Prior Only further degrades kinematic realism and topology compliance, suggesting that the approximate Gaussian prior alone cannot adequately capture realistic vehicle motion distributions.}

\crl{In contrast, full RAPID achieves a kinematic score of 0.507, a minADE of 2.492~m, an ORR of $0.169\%$, and an RCR of $99.775\%$.
Despite achieving a lower CSR than Motion Prototypes Only, full RAPID substantially improves all other metrics.
These results highlight the complementary roles of route-aligned motion prototypes and learned diffusion-based refinement: the former provide route-aware initialization, while the latter transforms samples drawn from the approximate prior into more realistic, accurate, and topology-consistent trajectories.}

\paragraph{\crl{Effects of Route Conditioning and Joint Denoising.}}
\crl{Having established the contribution of learned diffusion-based refinement, we further examine the roles of route conditioning (RC) and joint denoising (JD) within the diffusion model.
For the variant without RC, we remove explicit route conditioning from the denoiser while retaining the route-relative representation and route-informed prior.
For the variant without JD, we replace joint multi-vehicle denoising with independent per-vehicle denoising.}

\crl{As shown in Table~\ref{tab:rc_jd_ablation}, removing either RC or JD substantially degrades kinematic realism and topology compliance.
Removing RC increases ORR from $0.17\%$ to $13.7\%$ and decreases RCR from $99.8\%$ to $84.9\%$, highlighting the importance of explicitly incorporating reference-route information into the denoising process.
Similarly, removing JD increases ORR to $10.7\%$ and decreases RCR to $88.0\%$, indicating that joint denoising also contributes to topology-consistent generation.
Although both variants yield lower displacement errors, they exhibit substantially weaker kinematic realism and topology compliance.
These results highlight the complementary contributions of route conditioning and joint denoising to realistic and topology-consistent multi-vehicle motion generation.}

\paragraph{\crl{Sensitivity to Prior Variance.}}
\crl{In addition to the architectural components, the variance of the RI prior influences the initial sampling dispersion and may therefore affect the diversity and quality of generated trajectories.
To investigate whether insufficient prior variance contributes to the observed displacement accuracy gap, we vary the standard deviation of the initialization prior at inference time while keeping the trained model fixed.
Specifically, we scale the nominal standard deviation by $\gamma \in \{0.5, 1.0, 1.5, 2.0\}$, where $\gamma=1.0$ corresponds to the original configuration.}

\crl{As shown in Table~\ref{tab:prior_variance_sensitivity}, increasing the standard-deviation scale substantially increases both pairwise and endpoint diversity.
However, this increased diversity is accompanied by a progressive degradation in topology compliance, with ORR increasing from $0.0530\%$ to $1.4537\%$ and RCR decreasing from $99.9367\%$ to $98.3784\%$.
Increasing the scale beyond the nominal configuration does not improve minADE, whereas reducing the scale to 0.5 improves both minADE and minFDE at the expense of reduced diversity.
These findings suggest that the observed displacement errors cannot be simply attributed to insufficient prior variance.
Instead, prior variance governs a trade-off among motion diversity, displacement accuracy, and topology compliance.}

\begin{table*}[t]
    \centering
    \color{black}
    \begin{tabular}{ccccccc}
        \toprule
        Std. Scale & PD ($m$) $\uparrow$ & ED ($m$) $\uparrow$ & minADE $\downarrow$ & minFDE $\downarrow$ & ORR (\% $\downarrow$) & RCR (\% $\uparrow$) \\
        \midrule
        $0.5\times$ & 1.5924 & 4.1797 & \textbf{2.1683} & \textbf{5.4756} & \textbf{0.0530} & \textbf{99.9367} \\
        $1.0\times$ & 1.8660 & 5.0550 & \underline{2.4923} & 6.4519 & \underline{0.0619} & \underline{99.9175} \\
        $1.5\times$ & \underline{10.0456} & \underline{21.1885} & 2.6715 & \underline{6.4275} & 0.4036 & 99.5434 \\
        $2.0\times$ & \textbf{18.5461} & \textbf{33.8410} & 3.0138 & 6.6318 & 1.4537 & 98.3784 \\
        \bottomrule
    \end{tabular}
    \caption{\crl{Sensitivity of RAPID to the standard-deviation scale
    of the initialization prior on Argoverse~2.
    The trained model remains unchanged across all settings.
    Bold and underline indicate the best and second-best performance,
    respectively.}}
    \label{tab:prior_variance_sensitivity}
\end{table*}

\crl{Overall, these ablation and sensitivity analyses highlight the complementary roles of RAPID's components.
The route-relative representation provides geometric alignment, the RI prior provides route-aware initialization, and the learned joint denoiser refines the initialized samples under explicit route conditioning.
Furthermore, the sensitivity analysis reveals the importance of balancing sampling diversity and topology compliance through appropriate prior variance.}

\begin{table*}[h]
	\centering
	\small
     \resizebox{\linewidth}{!}{
	\begin{tabular}{ccccccccccccccc}
		\toprule
		\multirow{3}{*}{Method} & Meta ($\uparrow$) & \multicolumn{5}{c}{Kinematic Metric ($\uparrow$)} & \multicolumn{4}{c}{Interactive Metric ($\uparrow$)} & \multicolumn{3}{c}{Map Metric ($\uparrow$)} \\
		\cmidrule(lr){2-2}\cmidrule(lr){3-7}\cmidrule(lr){8-11}\cmidrule(lr){12-14}
		& Realism & Overall & \makecell[c]{Linear\\Speed} & \makecell[c]{Linear\\Acc.} & \makecell[c]{Angular\\Speed} & \makecell[c]{Angular\\Acc.} & Overall & \makecell[c]{Dist. To\\Object} & Collision & TTC & Overall & \makecell[c]{Dist. To\\Road Edge} & Offroad\\
		\midrule
		SMART & 0.626 & 0.382 & 0.500 & 0.281 & 0.415 & 0.323 & 0.709 & 0.418 & 0.736 & 0.945 &  \underline{0.864} & 0.764 & \underline{0.913}\\
		\midrule
		OptTrajDiff & \underline{0.647} & \underline{0.426} & \underline{0.517} & \underline{0.312} & \underline{0.481}  & 0.395 & 0.726 & \underline{0.488} & 0.735 & 0.947 & 0.859 & \underline{0.776} & 0.900\\
		\midrule
		VBD & 0.634 & 0.369 & 0.466 & 0.266 & 0.374 & 0.369 & \underline{0.747} & 0.470 & \underline{0.786} & \underline{0.948} & 0.860 & 0.768 & 0.906 \\
		\midrule
		CMG-DMC & 0.601 & 0.382 & 0.322 & 0.258 & 0.471 & \textbf{0.479} & 0.690 & 0.392 & 0.731 & 0.905 & 0.796 & 0.674 & 0.856 \\
		\midrule
		Ours & \textbf{0.673} & \textbf{0.449} & \textbf{0.553} & \textbf{0.315} & \textbf{0.488} & \underline{0.441} & \textbf{0.766} & \textbf{0.490} & \textbf{0.812} & \textbf{0.953} & \textbf{0.874} & \textbf{0.793} & \textbf{0.915} \\
		\bottomrule
	\end{tabular}
    }
	\caption{Quantitative comparison of RAPID with baseline methods in closed-loop simulation on the Argoverse 2 dataset.}
	\label{tab:closed-loop-eva}
\end{table*}

\subsubsection{Additional Results and Analysis for RQ5}
\paragraph{Closed-Loop Simulation Quality.}
Table~\ref{tab:closed-loop-eva} reports the component-wise WOSAC metrics for closed-loop simulation on the Argoverse~2 validation set. RAPID achieves the highest meta-realism score of 0.673 and the best aggregate kinematic, interaction, and map scores.
For kinematic realism, RAPID obtains the best linear-speed, linear-acceleration, and angular-speed scores of 0.553, 0.315, and 0.488, improving over the strongest baseline by 7.0\%, 1.0\%, and 1.5\%, respectively. It also achieves the second-best angular-acceleration score of 0.441. These results indicate that RAPID better preserves realistic motion patterns during recursive rollouts.
RAPID further performs best on all interaction metrics, achieving scores of 0.490, 0.812, and 0.953 for distance to objects, collision, and time to collision, respectively. Its aggregate interaction score reaches 0.766, exceeding the strongest baseline by 2.5\%. It also obtains the best distance-to-road-edge and off-road scores of 0.793 and 0.915, yielding the highest aggregate map score of 0.874. These results demonstrate improved interaction realism and road consistency in closed-loop simulation.

\paragraph{\crl{Kinematic Feasibility.}}
\crl{We further assess compliance with explicit vehicle kinematic constraints during closed-loop simulation.
As shown in Table~\ref{tab:kinematic_feasibility}, RAPID achieves a KFR of 74.0\%, substantially outperforming SMART (43.4\%) and closely matching OptTrajDiff (75.4\%).
These results demonstrate that RAPID maintains competitive kinematic feasibility during recursive rollouts, complementing its superior closed-loop distributional realism.
However, a feasibility gap remains relative to logged trajectories, motivating the incorporation of explicit vehicle kinematic constraints in future work.}

\begin{figure*}[!htbp]
    \centering
    \includegraphics[width=1.0\linewidth]{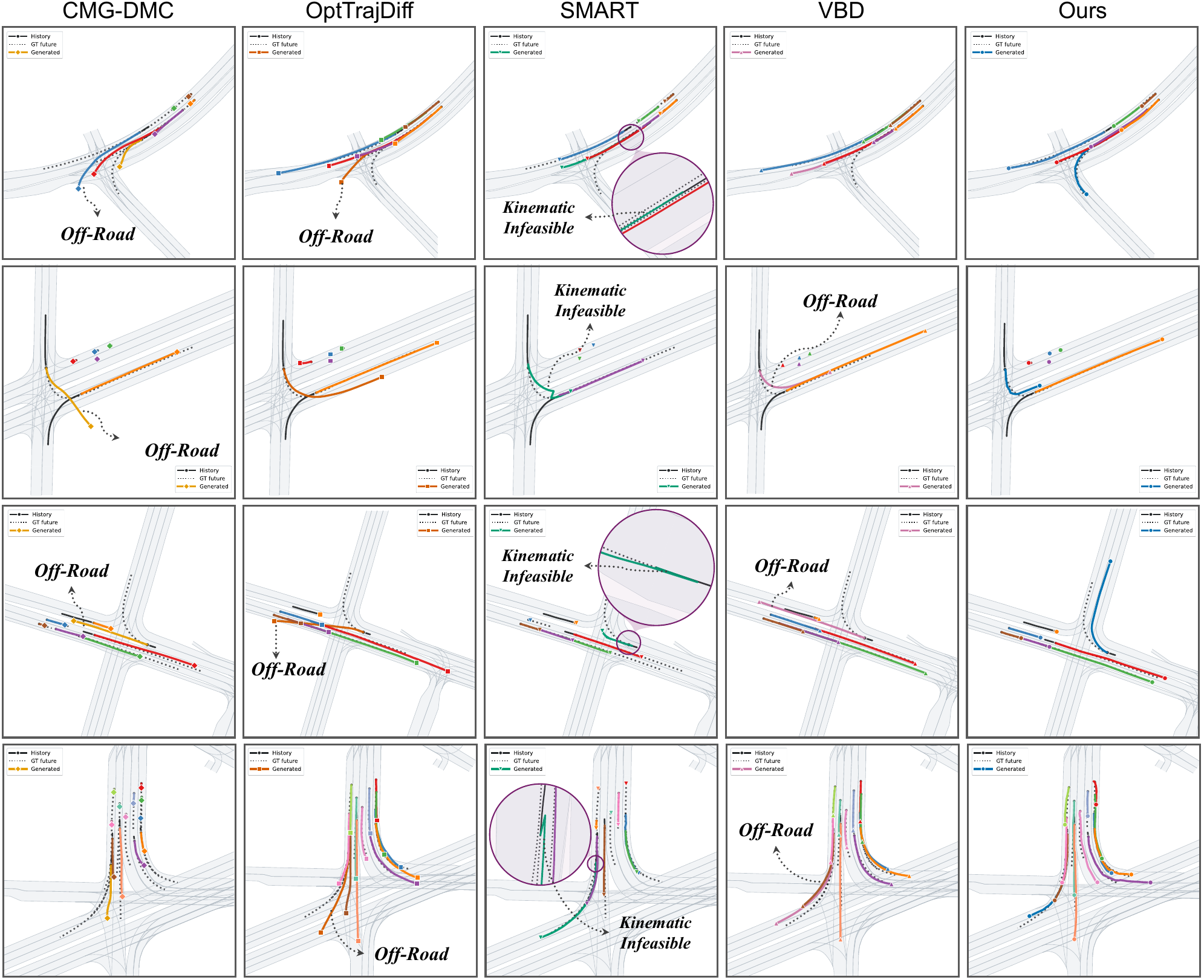}
    \caption{Additional qualitative comparison of RAPID with baseline methods in closed-loop simulation on Argoverse 2 validation dataset.}
    \label{fig:appendix_closed_loop}
\end{figure*}

\paragraph{Qualitative Results.}
Figure~\ref{fig:appendix_closed_loop} provides additional qualitative comparisons across diverse road layouts. RAPID generates smooth trajectories that remain continuous with the executed histories and aligned with lane geometry, whereas several baselines accumulate off-road deviations or kinematically infeasible motions. These observations are consistent with the quantitative results.

\subsection{\crl{Supplementary Experimental Results and Analyses}}
% \crl{Beyond the five research questions investigated in the main paper, we conduct additional analyses to examine the representation fidelity, reference-route dependence, applicability to challenging driving scenarios, and performance stability of RAPID.
% Specifically, we address the following four supplementary research questions (SRQs):}

% \begin{itemize}
%     \item \crl{\textbf{SRQ1:} How effectively does the compact Frenét latent representation preserve trajectory information?}
%     \item \crl{\textbf{SRQ2:} How accurately does RAPID select reference routes, and how does route selection affect displacement accuracy?}
%     \item \crl{\textbf{SRQ3:} How well does RAPID perform under challenging road geometries and complex lateral maneuvers?}
%     \item \crl{\textbf{SRQ4:} How stable are RAPID's performance improvements across independent random seeds?}
% \end{itemize}
\subsubsection{SRQ1: Fidelity of the Compact Frenét Representation}

\begin{figure*}[htbp]
    \centering
    \includegraphics[width=1.0\linewidth]{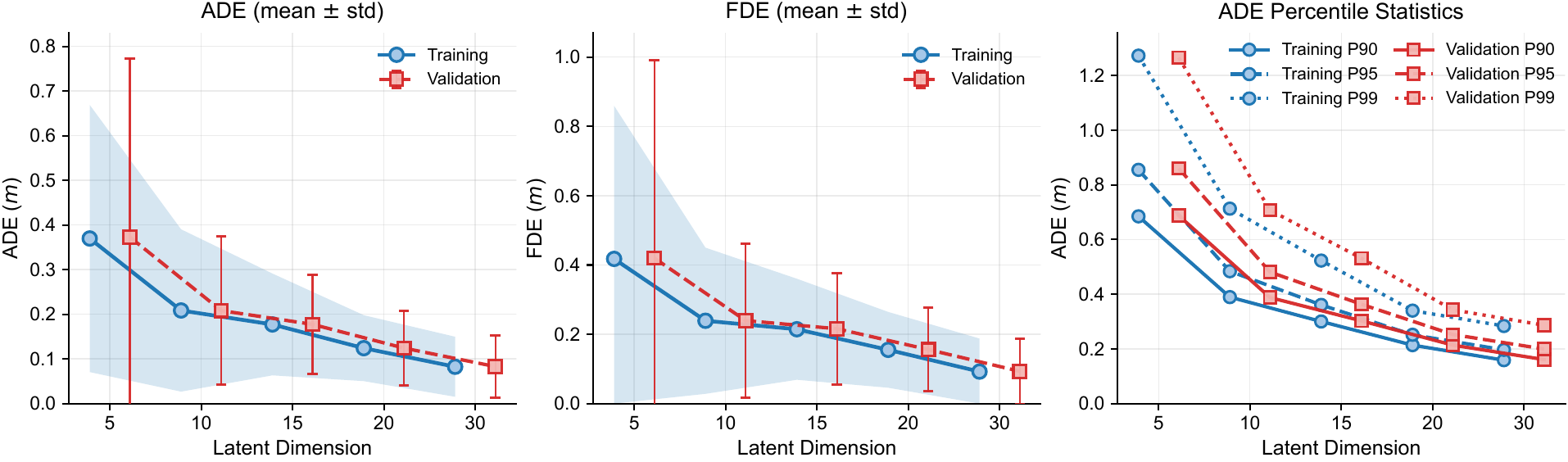}
    \caption{Reconstruction quality of the compact Fren{\'e}t latent representation under different latent dimensions. Mean, standard deviation, and percentile statistics are reported for ADE and FDE.}
    \label{fig:reconstruction_performance}
\end{figure*}

We evaluate the reconstruction performance of the linear mapping (LM) across different latent dimensions using ADE, FDE, and high-percentile errors. As shown in Figure~\ref{fig:reconstruction_performance}, reconstruction accuracy improves with latent dimension but gradually saturates. On the validation set, increasing the dimension from 5 to 10 reduces ADE from 0.3728 $m$ to 0.2082 $m$, whereas increasing it from 20 to 30 yields a smaller reduction from 0.1243 $m$ to 0.0829 $m$.

With a 10-dimensional latent space, the LM achieves an ADE of 0.2082 $m$ and an FDE of 0.2395 $m$, with P95 ADE below 0.5 $m$. Similar training and validation performance further indicates good generalization. 
% Balancing reconstruction fidelity and diffusion efficiency, we therefore set the latent dimension to 10, which preserves essential motion information while maintaining a compact generation space.
\crl{Considering the trade-off between reconstruction fidelity and latent dimensionality, we set the latent dimension to 10, which preserves essential motion information while maintaining a compact generative space.}

\subsubsection{\crl{SRQ2: Impact of Reference-Route Selection}}
\crl{At inference time, RAPID selects reference routes using only observed motion histories and map context.
Since multiple feasible routes may be consistent with the same observed history, the selected route does not necessarily match the route taken in the logged future.
Such route mismatches may lead to topology-compliant trajectories that nevertheless exhibit large displacement errors relative to the logged trajectories.
To investigate the extent to which reference-route selection contributes to the observed displacement accuracy gap between RAPID and OptTrajDiff, we evaluate route-selection accuracy and conduct two complementary analyses on the Argoverse~2 validation set.}

% \crl{\textbf{Reference-Route Selection Accuracy.}
% We evaluate the agreement between the history-selected route and the reference route that best matches the logged future trajectory.
% The history-only selection achieves an exact route-ID agreement of $40.2\%$, while the agreement at the high-level maneuver-intent level reaches $64.3\%$.
% These results highlight the ambiguity of inferring future routes from observed motion histories alone, particularly when multiple topologically feasible routes are available.}

\crl{\paragraph{Reference-Route Selection Accuracy.}
We evaluate the agreement between the history-selected reference route and the candidate route that best matches the logged future trajectory.
The history-only selection achieves an exact route-ID agreement of $40.23\%$ and a high-level maneuver-intent agreement of $64.28\%$.
However, RAPID's reference-route selector is designed to identify feasible routes consistent with the observed motion rather than explicitly predict the route taken in the logged future.
Since multiple feasible routes may correspond to the same observed history, a mismatch with the logged-future route does not necessarily indicate an invalid route selection.
Given a feasible reference route, RAPID aims to generate realistic and topology-consistent trajectories conditioned on that route.
Nevertheless, such route mismatches may increase displacement errors relative to the logged future, as further examined in the following analyses.}

\crl{\paragraph{Matched/Mismatched Subset Analysis.}
To examine the relationship between route-selection accuracy and displacement performance, we partition the evaluation set according to whether RAPID's history-selected route matches the logged-future route and evaluate both RAPID and OptTrajDiff on identical subsets.
As shown in Table~\ref{tab:route_selection_analysis}, RAPID achieves a lower minADE than OptTrajDiff on the route-matched subset (2.064 vs.\ 2.382~m), but exhibits a higher minADE on the route-mismatched subset (2.780 vs.\ 2.201~m). 
These results indicate that RAPID's relative disadvantage in displacement accuracy is concentrated in cases where the selected reference route differs from the logged-future route.}

\crl{\paragraph{Oracle-Route Analysis.}
To further isolate the influence of reference-route selection, we replace the history-selected route with the reference route that best matches the logged future, while keeping the trained RAPID model unchanged.
Under this oracle setting, RAPID's minADE decreases from 2.492 to 2.026~m, corresponding to an improvement of $18.7\%$.
Consequently, its minADE gap relative to OptTrajDiff changes from $+0.209$ to $-0.257$~m.
This experiment is intended as a diagnostic analysis rather than a standard inference setting, as logged future information is used exclusively for reference-route selection.}

\crl{Together, these results suggest that reference-route selection errors are a major contributor to RAPID's observed displacement accuracy gap relative to OptTrajDiff, although the exact
contribution cannot be uniquely quantified.
Importantly, a mismatch with the logged-future route does not necessarily imply an invalid generated trajectory, as alternative routes may also represent plausible future driving intentions.
These findings motivate further investigation of uncertainty-aware reference-route selection and generation conditioned on multiple candidate routes.}

\begin{table}[t]
    \centering
    \color{black}
    \caption{\crl{Impact of reference-route selection on displacement accuracy on the Argoverse~2 validation set.
    Matched and mismatched subsets are defined according to RAPID's history-only route selection.
    $\Delta$ denotes the minADE difference between RAPID and OptTrajDiff. The oracle setting changes only RAPID's reference-route selection.}}
    \label{tab:route_selection_analysis}
    \begin{tabular}{lccc}
        \toprule
        \multirow{2}{*}{Evaluation Setting}
        & \multicolumn{3}{c}{minADE ($m$) $\downarrow$} \\
        \cmidrule(lr){2-4}
        & OptTrajDiff & RAPID & $\Delta$ \\
        \midrule
        Route-matched & 2.382 & \textbf{2.064} & $-0.318$ \\
        Route-mismatched & \textbf{2.201} & 2.780 & $+0.579$ \\
        \midrule
        Full set (History) & 2.283 & 2.492 & $+0.209$ \\
        Full set (Oracle) & 2.283 & 2.026 & $-0.257$ \\
        \bottomrule
    \end{tabular}
\end{table}

\crl{\paragraph{Interplay between Prior Initialization and Route Selection.}
The ablation results in the main paper reveal a trade-off between topology compliance and displacement accuracy when replacing SG with RI.
Since RI initializes the reverse diffusion process around route-conditioned prototype regions, its displacement accuracy may be particularly sensitive to reference-route mismatches.
To investigate this effect, we compare SG and RI under both history-only route selection and oracle route selection, while retaining the incremental Frenét representation.}

\crl{As shown in Table~\ref{tab:prior_route_selection}, under history-only route selection, RI exhibits higher minADE and minFDE than SG, with gaps of 1.135~m and 3.041~m, respectively.
When the reference routes are matched to the logged futures, these gaps decrease to 0.562~m and 1.912~m, respectively.
These results indicate that reference-route mismatches amplify the displacement disadvantage of RI relative to SG.
Nevertheless, RI still yields higher displacement errors under oracle route selection, suggesting that route-selection mismatches alone do not fully explain the observed trade-off.
Route-informed initialization favors route-consistent motion patterns, potentially limiting coverage of the logged future.
Overall, these findings provide further insight into the trade-off between topology compliance and displacement accuracy introduced by the route-informed prior.}

\begin{table}[t]
    \centering
    \color{black}
    \caption{\crl{Comparison of SG and RI under history-only and
    oracle reference-route selection on Argoverse~2.
    $\Delta$ denotes the displacement error difference between
    RI and SG.}}
    \label{tab:prior_route_selection}
    \setlength{\tabcolsep}{4pt}
    \begin{tabular}{lccc}
        \toprule
        Route Selection & Prior & minADE $\downarrow$ & minFDE $\downarrow$ \\
        \midrule
        \multirow{3}{*}{History-only} & SG & \textbf{1.357} & \textbf{3.411} \\
        & RI & 2.492 & 6.452 \\
        & $\Delta$ & $+1.135$ & $+3.041$ \\
        \midrule
        \multirow{3}{*}{Oracle} & SG & \textbf{1.464} & \textbf{3.325} \\
        & RI & 2.026 & 5.237 \\
        & $\Delta$ & $+0.562$ & $+1.912$ \\
        \bottomrule
    \end{tabular}
\end{table}

\begin{figure*}[t]
    \centering
    \subfloat[Roundabout scenarios on rounD.]{
        \includegraphics[width=0.93\linewidth]{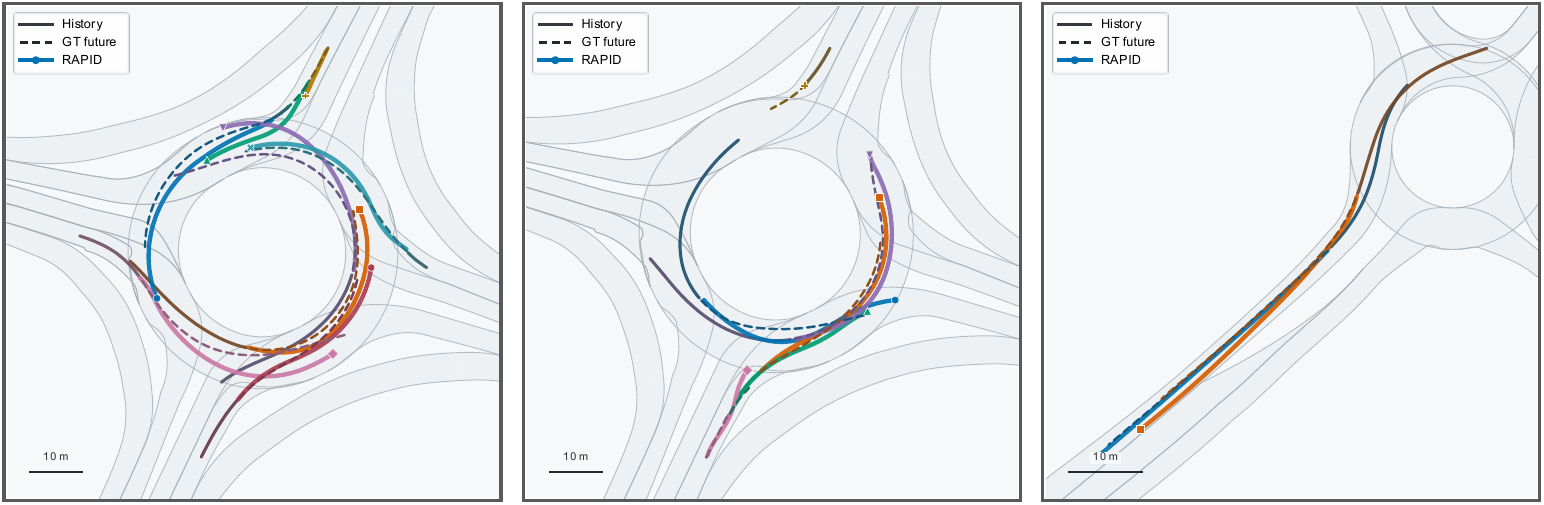}
        \label{fig:rounD_qualitative}
    }
    
    \subfloat[Lane-change scenarios on Argoverse~2.]{
        \includegraphics[width=0.93\linewidth]{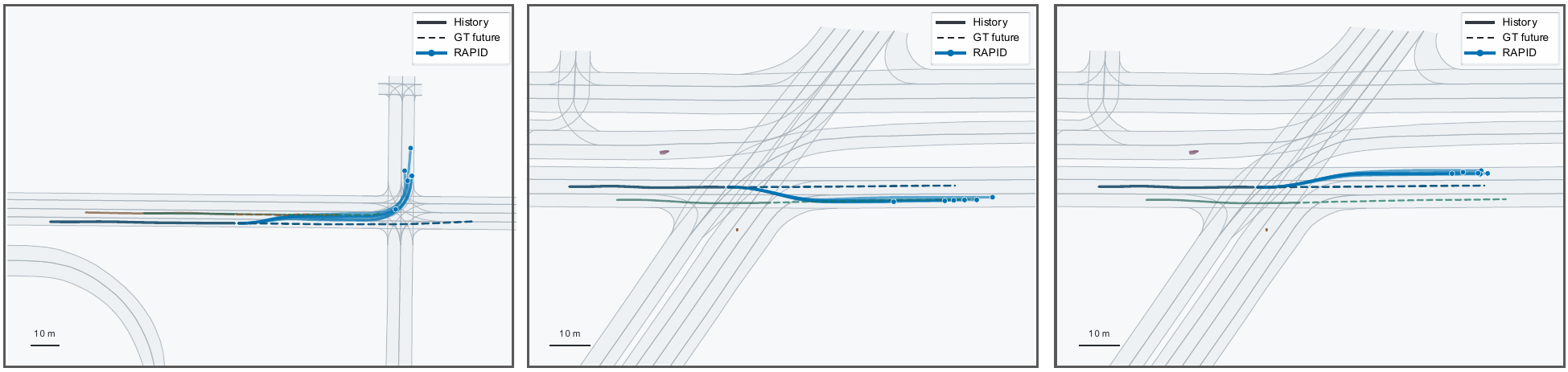}
        \label{fig:LC_qualitative}
    }
    \caption{Qualitative examples of RAPID-generated trajectories under challenging road geometries and maneuvers.}
    \label{fig:challenging_scenarios}
\end{figure*}

\subsubsection{\crl{SRQ3: Generation under Challenging Road Geometries and Maneuvers}}
\crl{RAPID's route-conditioned Frenét formulation relies on the availability of valid and sufficiently smooth reference routes.
However, the aggregate evaluations on Argoverse~2 and WOMD do not explicitly examine its performance under challenging road geometries or maneuvers involving large lateral deviations from reference routes.
To this end, we conduct two targeted evaluations on the rounD dataset and an Argoverse~2 lane-change (LC) subset to assess RAPID's performance under sustained high-curvature road geometry and lane changes involving substantial lateral displacement and lane-sequence transitions, respectively.}

\crl{Both evaluations use the same RAPID model trained on Argoverse~2, without additional training or fine-tuning.
First, we directly evaluate the model on the rounD dataset~\cite{Krajewski2020rounD}, which contains naturalistic vehicle trajectories at roundabouts and therefore provides a testbed for generation under sustained high-curvature road geometry.
Second, we evaluate the model on an Argoverse~2 lane-change subset identified using only observed states and map topology, without accessing logged future trajectories during subset construction.
This subset evaluates generation under substantial lateral motion and lane-sequence transitions.
We report the same kinematic, displacement, and topology-compliance metrics as in the main experiments.}

\begin{table}[t]
    \centering
    \color{black}
    \caption{\crl{Additional evaluation of RAPID on high-curvature roundabout
    and lane-change scenarios. The same trained model is used without
    additional training or fine-tuning.}}
    \label{tab:additional_challenging_scenarios}
    \setlength{\tabcolsep}{1.2pt}
    \begin{tabular}{cccccc}
        \toprule
         Data & Kin. $\uparrow$ & minADE $\downarrow$ & minFDE $\downarrow$ & ORR (\% $\downarrow$) & RCR (\% $\uparrow$) \\
        \midrule
        rounD & 0.535 & 2.224 & 2.865 & 0.000 & 98.72 \\
        LC & 0.446 & 4.426  & 9.834 & 0.000 & 100.00 \\
        \bottomrule
    \end{tabular}
\end{table}

\begin{table*}[t]
    \centering
    \color{black}
    \caption{\crl{Performance comparison across three independent random seeds on Argoverse~2 and WOMD.
    Results are reported as mean $\pm$ standard deviation. Bold indicates the best mean performance.}}
    \label{tab:multi_seed_evaluation}
    \setlength{\tabcolsep}{4pt}
    \begin{tabular}{cccccc}
        \toprule
        Method & Kinematic Metric ($\uparrow$) & minADE $\downarrow$ & minFDE $\downarrow$ & ORR (\% $\downarrow$) & RCR (\% $\uparrow$) \\
        \midrule
        \multicolumn{6}{c}{\textit{Testing Performance on Argoverse 2}} \\
        \midrule
        OptTrajDiff & $0.449 \pm 0.000$ & $\mathbf{1.892 \pm 0.114}$ & $\mathbf{4.873 \pm 0.801}$ & $1.568 \pm 0.003$ & $97.305 \pm 0.039$ \\
        Ours & $\mathbf{0.502 \pm 0.000}$ & $2.720 \pm 0.039$ & $7.063 \pm 0.282$ & $\mathbf{0.056 \pm 0.010}$ & $\mathbf{99.922 \pm 0.016}$ \\
        \midrule
        \multicolumn{6}{c}{\textit{Cross-dataset Generalization Performance on WOMD}} \\
        \midrule
        OptTrajDiff & $0.472 \pm 0.000$ & $\mathbf{1.205 \pm 0.023}$ & $\mathbf{3.110 \pm 0.163}$ & $13.393 \pm 0.001$ & $84.613 \pm 0.950$ \\
        Ours & $\mathbf{0.480 \pm 0.003}$ & $1.613 \pm 0.088$ & $3.234 \pm 0.114$ & $\mathbf{0.460 \pm 0.307}$ & $\mathbf{99.550 \pm 0.352}$ \\
        \bottomrule
    \end{tabular}
\end{table*}

\crl{\paragraph{Quantitative Results.}}
\crl{As shown in Table~\ref{tab:additional_challenging_scenarios}, RAPID achieves an ORR of $0.000\%$ and an RCR of $98.72\%$ on rounD.
These results indicate that, when a valid reference route is available, RAPID maintains strong drivable-area and lane-connectivity compliance under sustained high-curvature roundabout geometry.
On the Argoverse~2 lane-change subset, RAPID achieves an ORR of $0.000\%$ and an RCR of $100.00\%$, indicating that the generated trajectories remain within the drivable area and on lane sequences topologically reachable from the final observed lane, despite the substantial lateral motion and lane-sequence transitions involved in these cases.
Because minADE and minFDE quantify agreement with the logged future rather than map feasibility, they are reported as complementary measures; ORR and RCR more directly assess the topology-compliance question
considered in this evaluation.}

\crl{\paragraph{Qualitative Results.}
Figure~\ref{fig:challenging_scenarios} further illustrates RAPID's generation capability under challenging road geometries and maneuvers.
In roundabout scenarios, RAPID generates smooth vehicle trajectories that remain aligned with curved approach and circulating lanes despite sustained high curvature.
In lane-change scenarios, RAPID generates motions involving substantial lateral displacement and transitions between adjacent lanes while remaining consistent with the underlying road structure.
Notably, some generated trajectories exhibit different lane transitions or turning maneuvers from the logged futures, illustrating RAPID's ability to generate alternative road-consistent motions.
These qualitative observations complement the quantitative topology-compliance results.}

\crl{
Overall, these targeted results extend the aggregate benchmark evaluation to challenging curved-road and lane-transition settings, while retaining the assumption that valid reference routes can be extracted from the map.}

\subsubsection{\crl{SRQ4: Performance Stability across Random Seeds}}
\crl{The main experimental results are obtained from a single run, which may not fully characterize the variability of model performance under different random seeds.
To assess the stability of RAPID's performance improvements, we independently train RAPID and OptTrajDiff using three random seeds and evaluate the resulting models on Argoverse~2 and WOMD, following the same evaluation protocols as in RQ1 and RQ2.
We report the mean and standard deviation of each metric across the three independent runs.}

\crl{As shown in Table~\ref{tab:multi_seed_evaluation}, RAPID achieves higher mean kinematic scores and substantially better topology compliance than OptTrajDiff on both datasets.
On Argoverse~2, RAPID improves the mean kinematic score from 0.449 to 0.502, reduces the mean ORR from 1.568\% to 0.056\%, and increases the mean RCR from 97.305\% to 99.922\%.
Under zero-shot evaluation on WOMD, RAPID maintains a higher kinematic score of $0.480 \pm 0.003$ compared with $0.472 \pm 0.000$ for OptTrajDiff, while reducing the mean ORR by 96.6\% and improving the mean RCR by 14.937 percentage points.
Although RAPID exhibits higher displacement errors, these multi-seed results are consistent with the main experimental findings and suggest that its advantages in kinematic realism and topology compliance are not specific to a particular random seed.}

\subsection{Limitations and Future Work}
% RAPID currently generates only vehicle trajectories and does not explicitly model pedestrians or cyclists, whose motion patterns, interactions, and map constraints differ from lane-following vehicles. Extending RAPID with agent-specific representations, spatial conditions, and dynamics models, as in heterogeneous-agent methods such as VBD~\cite{Huang2026Versatile}, would enable more comprehensive traffic scenario generation.

% RAPID also does not impose explicit vehicle-dynamics constraints or hard bounds on acceleration, curvature, yaw rate, and steering. Although the generated trajectories exhibit strong kinematic realism, some may remain difficult to execute. Future work could incorporate differentiable dynamics constraints, project trajectories onto dynamically feasible sets, or generate control commands for rollout through a vehicle dynamics model.

\crl{\paragraph{Reference-Route Dependence and Selection Uncertainty.}
RAPID relies on valid and sufficiently smooth reference routes extracted from reliable lane-level maps.
Although the additional evaluations demonstrate strong topology compliance in high-curvature and lane-change scenarios, the current framework remains limited in unstructured environments or severely degraded maps, where route extraction and Frenét projection may become ambiguous or invalid.
Moreover, uncertainty in history-based route selection may lead to larger displacement errors, even when the generated trajectories remain topologically feasible.
Future work could investigate robust reference-route extraction, uncertainty-aware route selection, and hybrid route-conditioned and route-free representations to extend RAPID to more diverse driving environments.}

\crl{\paragraph{Adaptive Prior Variance.}
The route-informed Gaussian prior provides an approximate initialization distribution rather than an exact characterization of the conditional latent distribution.
Our sensitivity analysis reveals a trade-off among motion diversity, displacement accuracy, and topology compliance as the prior variance changes.
Consequently, a fixed variance configuration may be suboptimal across heterogeneous driving scenarios and motion patterns.
Future work could explore adaptive covariance estimation conditioned on route geometry, observed motion states, and scene context to better balance these generation objectives.}

\crl{\paragraph{Heterogeneous Agent Modeling.}
RAPID currently focuses on vehicle motion generation and does not explicitly model pedestrians or cyclists, whose motion patterns, interactions, and spatial constraints differ from those of vehicles.
The route-relative representation may not be directly applicable to agents whose motions are less constrained by lane topology.
Extending RAPID with agent-specific representations, spatial conditions, and motion models, as in heterogeneous-agent methods such as VBD~\cite{Huang2026Versatile}, would enable more comprehensive and realistic traffic scenario generation.}

\crl{\paragraph{Kinematic and Dynamic Feasibility.}
RAPID does not explicitly impose vehicle kinematic or dynamic constraints, such as hard bounds on acceleration, curvature, yaw rate, and steering.
Although RAPID achieves substantially higher kinematic feasibility than the evaluated baselines in open-loop generation and competitive performance in closed-loop simulation, some generated motions still violate acceleration or steering curvature constraints.
The remaining feasibility gap relative to logged trajectories highlights the limitations of relying on learned motion distributions without explicit kinematic constraints.
Future work could incorporate differentiable vehicle dynamics constraints into the diffusion process, project generated trajectories onto dynamically feasible sets, or directly generate control commands for rollout through a vehicle dynamics model.}